\pdfoutput=1
\documentclass[10pt]{article}

\usepackage{boxedpaper}
\paperpreset{Delta}
\usepackage[round,authoryear]{natbib}
\usepackage{amsmath,amssymb,mathtools,bm}
\usepackage{graphicx}
\usepackage{booktabs}
\usepackage{colortbl}
\usepackage{multirow}
\usepackage{makecell}
\usepackage{tabularx}
\usepackage{array}
\usepackage{tikz}
\usepackage{adjustbox}
\usepackage{placeins}
\usepackage{enumitem}
\usepackage{wrapfig}
\usepackage{listings}
\usepackage{pgfplots}
\pgfplotsset{compat=1.17}

\usetikzlibrary{arrows.meta,positioning,fit,calc,backgrounds,decorations.pathreplacing,shapes.geometric,shapes.symbols}
\usepackage[capitalize,noabbrev]{cleveref}
\crefname{appendix}{Appendix}{Appendices}

\newcommand{\name}{ReWorldModel}
\newcommand{\nameshort}{ReWM}

\newcommand{\enc}{f_\theta}
\newcommand{\pred}{g_\phi}
\newcommand{\z}[1]{z_{#1}}
\newcommand{\zhat}[1]{\hat z_{#1}}
\newcommand{\fwd}{\rightarrow}
\newcommand{\bwd}{\leftarrow}
\newcommand{\Lf}{\mathcal{L}_{\mathrm{forward}}}
\newcommand{\Lb}{\mathcal{L}_{\mathrm{backward}}}
\newcommand{\Lsig}{\mathcal{L}_{\mathrm{SIGReg}}}

\newcommand{\pmstd}[2]{#1{\scriptsize\,$\pm$\,#2}}
\newcommand{\best}[1]{\textbf{#1}}


\definecolor{figline}{HTML}{2B2B2B}
\definecolor{figblue}{HTML}{BCD3E0}
\definecolor{figbluebg}{HTML}{E4ECF2}
\definecolor{figorange}{HTML}{E8B08F}
\definecolor{figorangebg}{HTML}{F8EDD8}
\definecolor{figgreen}{HTML}{9CC9B1}
\definecolor{figpurple}{HTML}{D7C2D2}
\definecolor{figgrey}{HTML}{F2F2F2}
\definecolor{figgreybg}{HTML}{F1EEF0}
\definecolor{tabpos}{HTML}{5FAF7F}
\definecolor{tabneg}{HTML}{E06C5A}

\definecolor{oursframe}{HTML}{2F6DB5}
\newcommand{\tmark}[1]{\tikz[remember picture,overlay]\coordinate (#1);}
\newcommand{\tmtop}[1]{\raisebox{\arraystretch\ht\strutbox}{\tmark{#1}}}
\newcommand{\tmbot}[1]{\raisebox{-\arraystretch\dp\strutbox}{\tmark{#1}}}

\newcolumntype{G}{c|}
\newlength{\grprowh}
\newcommand{\rotlabel}[2]{\setlength{\grprowh}{\arraystretch\normalbaselineskip}%
  \rotatebox[origin=c]{90}{\parbox{\dimexpr#1\grprowh-3pt\relax}{\centering\scriptsize\linespread{0.9}\selectfont#2}}}
\newcommand{\grplabel}[3][]{\multirow{-#2}{*}{\rotlabel{#2}{\ifx b#1\bfseries\fi#3}}}
\newcommand{\vlinetabs}[1][1.15]{\renewcommand{\arraystretch}{#1}\setlength{\aboverulesep}{0pt}\setlength{\belowrulesep}{0pt}}

\newif\ifshortpaper

\definecolor{eqz}{HTML}{2F6DB5}
\definecolor{eqf}{HTML}{C8642A}
\definecolor{eqb}{HTML}{7D4E9F}
\definecolor{eqg}{HTML}{2E8B57}
\definecolor{eqlab}{HTML}{6B6B6B}
\newcommand{\cz}[1]{{\color{eqz}#1}}
\newcommand{\cf}[1]{{\color{eqf}#1}}
\newcommand{\cb}[1]{{\color{eqb}#1}}
\newcommand{\cg}[1]{{\color{eqg}#1}}
\newcommand{\eqlabel}[1]{\text{\scriptsize\color{eqlab}\renewcommand{\arraystretch}{0.75}\begin{tabular}{@{}c@{}}#1\end{tabular}}}
\newcommand{\ub}[2]{\underbrace{#1}_{\eqlabel{#2}}}

\lstdefinestyle{plan}{language=Python, basicstyle=\ttfamily\footnotesize, columns=fullflexible, keepspaces=true,
  keywordstyle=\color{eqb}\bfseries, commentstyle=\color{eqlab}\itshape, stringstyle=\color{eqg},
  showstringspaces=false, aboveskip=2pt, belowskip=0pt, backgroundcolor=\color{gray!8}, frame=single, rulecolor=\color{gray!8},
  framesep=6pt, xleftmargin=8pt, xrightmargin=8pt, framexleftmargin=2pt,
  morekeywords={True,False,None}, escapeinside={(*}{*)}}

\shortpapertrue

\papertitle{Bidirectional Latent World Models}
\paperauthors{Filipe Laitenberger, Patrick Haller, Alan Akbik}
\paperaffiliations{Humboldt Universit\"at zu Berlin}
\paperabstract{Planning with a latent world model typically involves rolling out candidate action sequences forward from the current observation, which degrades whenever the goal lies beyond the planning horizon. We introduce \textbf{\name}, a joint-embedding predictive world model that learns dynamics in both directions of time through a single shared predictor, requiring only learned direction embeddings as extra parameters. During planning, we roll out random action sequences backward from a given or generated goal so that the imagined preceding states serve as subgoals for an unchanged forward planner, without requiring stored observations, learned temporal distances, subgoal generators or policies. Moreover, a separate backward predictor can be fitted to any frozen world model without altering its original weights. Across all four environments of LeWorldModel (Two-Room, PushT, Reacher and Cube) and nine-room mazes, \name{} consistently outperforms compute-matched forward planners, raising distant-goal success by more than 15 percentage points in PushT, 20 in Two-Room and 30 in nine-room mazes while retaining nearly the full gain on goals generated from task descriptions via flow matching. This advantage persists under irreversible one-way doors, where learned backward rollouts solve more than twice as many distant tasks as reversing actions with the forward predictor. Furthermore, extending backward subgoals to hierarchical planning reaches over half of the most distant multi-room goals with a two-level \nameshort{} model (versus under one tenth for forward planning) while raising distant-goal success of a pretrained three-level H-JEPA model by nearly 20 points in four-room navigation and visual AntMaze. Learning bidirectional dynamics thus provides a simple, general mechanism for extending the planning horizon of joint-embedding world models.
}
\paperfooter{%
\paperinfoitem{Code:}{\texttt{github.com/Thiggel/ReWorldModel}}
\paperinfoitem{Keywords:}{World Models, Joint-Embedding Predictive Architectures, Planning, Representation Learning}
}

\begin{document}
\makepaperheader

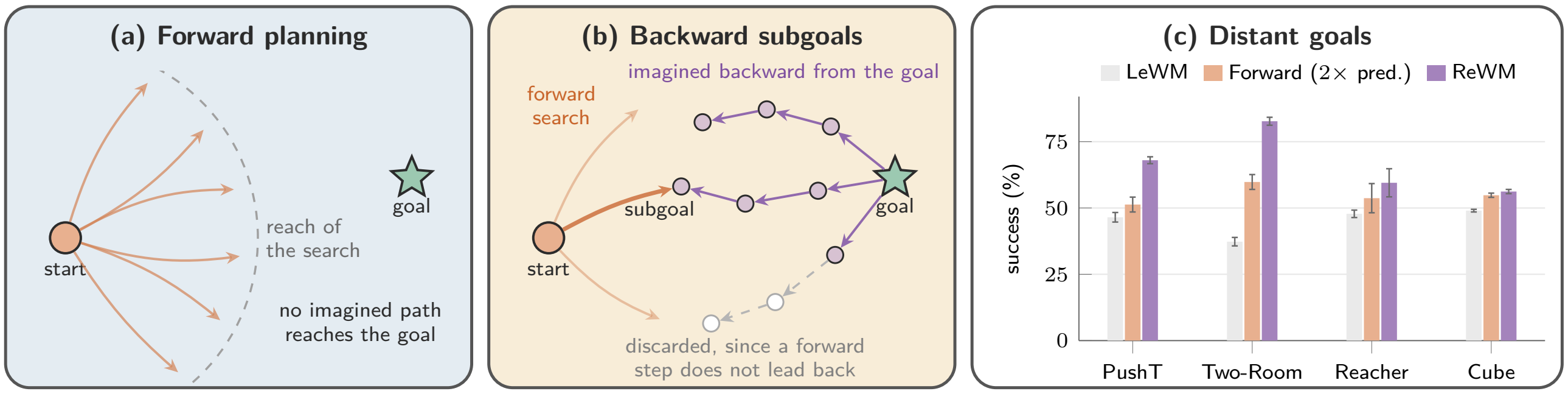
\begin{figure}[!h]
\centering
\resizebox{0.96\linewidth}{!}{
\begin{tikzpicture}[
  font=\sffamily\footnotesize,
  line width=0.8pt,
  arr/.style={-{Stealth[length=4.5pt,width=4pt]}, line width=0.8pt},
  lab/.style={font=\sffamily\scriptsize, text=figline, inner sep=1.5pt},
  ptitle/.style={font=\sffamily\bfseries\small, text=figline},
  panel/.style={rounded corners=8pt, line width=1.0pt, draw=figline!80},
  st/.style={circle, draw=figline, fill=figorange, minimum size=0.36cm, inner sep=0pt},
  gl/.style={star, star points=5, star point ratio=2.2, draw=figline, fill=figgreen, minimum size=0.5cm, inner sep=0pt},
  pt/.style={circle, draw=figline, line width=0.6pt, minimum size=0.19cm, inner sep=0pt},
  kept/.style={pt, fill=figpurple},
  dropped/.style={pt, fill=white, draw=figline!40},
  fro/.style={arr, draw=eqf!80, line width=0.8pt},
  bro/.style={arr, draw=eqb!85, line width=0.8pt},
  bad/.style={arr, draw=figline!35, dashed, line width=0.7pt},
]
\def\yb{0}\def\yt{4.45}
\begin{scope}
  \node[st] (s) at (0.7,1.75) {};
  \node[gl] (g) at (4.75,2.45) {};
  \node[lab, below=1pt of s] {start};
  \node[lab, below=1pt of g] {goal};
  \begin{scope}
    \clip (0.05,0.05) rectangle (5.35,3.7);
    \draw[figline!45, dashed, line width=0.7pt] (s) circle (2.25);
  \end{scope}
  \foreach \ang/\bend in {62/12, 38/-10, 16/14, -6/-12, -28/10, -50/-8} {
    \draw[fro, opacity=0.7] (s) to[bend left=\bend] ($(s)+(\ang:2.05)$);
  }
  \node[lab, text=figline!70, align=left, anchor=west, fill=figbluebg] at (2.98,1.75) {reach of\\the search};
  \node[lab, align=center] at (4.15,0.75) {no imagined path\\reaches the goal};
\end{scope}
\begin{scope}[xshift=5.65cm]
  \node[st] (s) at (0.7,1.75) {};
  \node[gl] (g) at (4.75,2.45) {};
  \node[lab, below=1pt of s] {start};
  \node[lab, below=1pt of g] {goal};
  \node[kept] (a1) at (4.0,3.05) {}; \node[kept] (a2) at (3.25,3.25) {}; \node[kept] (a3) at (2.5,3.1) {};
  \node[kept] (b1) at (3.85,2.3) {}; \node[kept] (b2) at (3.0,2.15) {}; \node[kept] (b3) at (2.25,2.35) {};
  \node[kept] (c1) at (4.05,1.55) {}; \node[dropped] (c2) at (3.35,1.0) {}; \node[dropped] (c3) at (2.6,0.75) {};
  \draw[bro] (g) -- (a1); \draw[bro] (a1) -- (a2); \draw[bro] (a2) -- (a3);
  \draw[bro] (g) -- (b1); \draw[bro] (b1) -- (b2); \draw[bro] (b2) -- (b3);
  \draw[bro] (g) -- (c1); \draw[bad] (c1) -- (c2); \draw[bad] (c2) -- (c3);
  \node[lab, text=figline!60, anchor=north, align=center] at ($(c3)+(0.4,-0.1)$) {discarded, since a forward\\step does not lead back};
  \draw[fro, opacity=0.45] (s) to[bend left=14] (1.75,3.25);
  \draw[fro, opacity=0.45] (s) to[bend right=12] (2.0,0.8);
  \draw[fro, line width=1.4pt] (s) to[bend left=8] (b3);
  \node[lab, text=eqb] at (3.45,3.68) {imagined backward from the goal};
  \node[lab, text=eqf, align=center] at (0.85,3.3) {forward\\search};
  \node[lab, anchor=north] at ($(b3)+(-0.25,-0.1)$) {subgoal};
\end{scope}
\begin{scope}[xshift=11.3cm]
\begin{axis}[
  at={(1.25cm,0.55cm)}, anchor=south west,
  width=5.45cm, height=2.85cm, scale only axis,
  ybar=0.6pt, bar width=5.2pt, ymin=0, ymax=92, ytick={0,25,50,75},
  symbolic x coords={PushT,Two-Room,Reacher,Cube}, xtick=data, enlarge x limits=0.15,
  tick label style={font=\sffamily\scriptsize}, label style={font=\sffamily\scriptsize},
  ylabel={success (\%)},
  axis line style={figline!70}, tick style={figline!70}, ymajorgrids, grid style={figline!12},
  axis x line*=bottom, axis y line*=left,
  legend style={font=\sffamily\scriptsize, draw=none, fill=none, at={(0.5,1.0)}, anchor=south, legend columns=-1,
    /tikz/every even column/.append style={column sep=3pt}},
  legend image code/.code={\draw[#1, draw=none] (0cm,-0.08cm) rectangle (0.22cm,0.1cm);},
  error bars/y dir=both, error bars/y explicit, error bars/error bar style={line width=0.5pt, figline!70},
  error bars/error mark options={rotate=90, mark size=1pt, line width=0.5pt, figline!70},
]
\addplot[fill=figgrey!70!black!25, draw=none] coordinates
  {(PushT,46.5) +- (0,1.8) (Two-Room,37.3) +- (0,1.6) (Reacher,47.8) +- (0,1.4) (Cube,49.0) +- (0,0.5)};
\addplot[fill=figorange, draw=none] coordinates
  {(PushT,51.3) +- (0,2.8) (Two-Room,59.8) +- (0,2.8) (Reacher,53.7) +- (0,5.5) (Cube,54.8) +- (0,0.8)};
\addplot[fill=eqb!70, draw=none] coordinates
  {(PushT,68.0) +- (0,1.3) (Two-Room,82.7) +- (0,1.5) (Reacher,59.5) +- (0,5.3) (Cube,56.2) +- (0,0.8)};
\legend{LeWM, Forward ($2\times$ pred.), \nameshort}
\end{axis}
\end{scope}
\begin{scope}[on background layer]
  \draw[panel, fill=figbluebg] (0,\yb) rectangle (5.45,\yt);
  \draw[panel, fill=figorangebg] (5.65,\yb) rectangle (11.1,\yt);
  \draw[panel, fill=white] (11.3,\yb) rectangle (18.2,\yt);
\end{scope}
\node[ptitle, anchor=north] at (2.725,\yt-0.08) {(a) Forward planning};
\node[ptitle, anchor=north] at (8.375,\yt-0.08) {(b) Backward subgoals};
\node[ptitle, anchor=north] at (14.75,\yt-0.08) {(c) Distant goals};
\end{tikzpicture}}
\caption{\textbf{Planning towards distant goals.} (a)~Forward rollouts from the current state fail to reach a distant goal. (b)~In \name{}, we roll out actions backward from the goal so that forward planning can target the kept preceding states. (c)~Distant-goal success rates of LeWorldModel, the best compute-matched forward planner and \nameshort{} with backward subgoals.}
\label{fig:teaser}
\end{figure}

\section{Introduction}
\label{sec:intro}

World models enable an agent to plan by imagining the outcomes of candidate action sequences from recorded trajectories before acting~\citep{ha2018worldmodels,hafner2023dreamerv3,hansen2024tdmpc2}. A recent family follows the joint-embedding predictive architecture~\citep{lecun2022path,assran2023ijepa}, encoding each observation image into a compact latent vector while predicting the next latent from the current latent and an action without reconstructing pixels~\citep{zhou2025dinowm,sobal2025pldm,maes2026lewm}. Paired with a regularizer that prevents latent collapse, these models train end to end directly on reward-free offline trajectories~\citep{balestriero2025lejepa,maes2026lewm}.

To reach a goal given as an observed image or generated from a task description, a standard planner samples candidate action sequences, rolls them out autoregressively and selects the trajectory ending closest to the goal latent~\citep{rubinstein2004cem,pinneri2020icem}. While reliable at short horizons, forward search degrades rapidly as the goal moves further away (\cref{fig:teaser}a), because Euclidean latent distance misrepresents true path length across walls or multi-step manipulation stages whenever no rollout reaches the goal. Sampling more sequences or extending the forward horizon helps only modestly, since all rollouts still start from the current state while prediction errors compound over longer horizons.

Intermediate subgoals bring planning back within the short-horizon regime, while recent analysis identifies subgoal selection as the central bottleneck of latent world model planning~\citep{caselli2026mindgappromisespitfalls}. Prior approaches obtain subgoals either by searching graphs over stored observations~\citep{eysenbach2019sorb,oved2026shorthopslongplans,sakib2026longhorizonplanninglatentworld} or by training auxiliary subgoal generators and temporal distance networks~\citep{cheng2026sagesubgoalconditionedactiongeneration,moukheiber2026longcloselearnedtemporal}. Instead, we derive subgoals directly from the learned dynamics of the world model. Since every recorded transition contains both preceding and following states, the same offline trajectories supervising forward dynamics can simultaneously supervise backward dynamics, allowing us to roll out trajectories backward from the goal so that forward search targets preceding states only a few actions away from it.

We implement this idea in \name{} (\nameshort), extending LeWorldModel with backward transitions through a single shared predictor distinguished solely by learned direction embeddings (\cref{fig:teaser}b and \cref{fig:overview}). During planning, we roll out random action sequences backward from the goal so that the resulting states serve as subgoals for an unchanged forward planner, optionally verifying each backward step with the forward direction. For any existing forward-only world model, a separate backward predictor can alternatively be fitted to its frozen latents without modifying the original weights.

We evaluate \name{} across all four environments of LeWorldModel~\citep{maes2026lewm}, nine-room mazes and pretrained H-JEPA~\citep{zhang2026hjepa}, always comparing against forward planners given at least as many predictor calls. Across distant goals, backward subgoals lift success over compute-matched forward baselines by more than 15 percentage points in PushT, 20 in Two-Room and 30 in nine-room mazes while preserving nearly the full gain on frozen models. Moreover, we examine three practical regimes characterizing where bidirectional planning helps most. First, comparing with stored-observation graphs shows that stored memory reaches higher accuracy in seen mazes, whereas buffer-free backward subgoals match large unrelated buffers in unseen mazes and boost sparse test-maze memory. Second, backward subgoals retain strong gains under irreversible one-way doors (more than doubling negated-action forward rollouts), stochastic dynamics and goals synthesized via conditional flow matching. Third, hierarchical backward planning solves over half of the most distant multi-room goals with a two-level \nameshort{} model (versus under one tenth forward) while lifting pretrained three-level H-JEPA by nearly 20 points in four-room navigation and visual AntMaze.

In summary, this work makes three main contributions to latent world model planning.
\begin{itemize}[leftmargin=*,itemsep=0pt,topsep=1pt]
\item We train a joint-embedding world model in both directions of time with one shared predictor, adding only learned direction embeddings (\cref{sec:s-backward}).
\item We introduce a bidirectional planner that rolls out subgoals backward from a given or generated goal without stored observations, extending the same principle to hierarchical planning (\cref{sec:s-planning,sec:s-multi}).
\item We show across flat, frozen and hierarchical world models that backward subgoals substantially improve distant-goal planning over compute-matched forward planners, including under irreversibility, stochasticity, generated goals and unseen layouts (\cref{sec:experiments}).
\end{itemize}

\section{Preliminaries}
\label{sec:prelim}

Throughout the paper, we mark latents of observed images in \textcolor{eqz}{blue}, forward predictions in \textcolor{eqf}{orange}, backward predictions in \textcolor{eqb}{purple} and the goal in \textcolor{eqg}{green}.

\paragraph{Joint-embedding world models} Recent visual world models follow the joint-embedding predictive architecture, predicting representations of future observations without reconstructing raw pixels~\citep{lecun2022path,assran2023ijepa,bardes2024vjepa}. DINO-WM fits a predictor atop a frozen visual encoder~\citep{zhou2025dinowm} while V-JEPA~2 adds action conditioning to a pretrained video encoder~\citep{assran2025vjepa2}, whereas PLDM and LeWorldModel train encoder and predictor jointly from pixels~\citep{sobal2025pldm,maes2026lewm}. All of these approaches plan exclusively through forward rollouts from the current observation.

\paragraph{LeWorldModel} Given an offline dataset of trajectories $(o_1, a_1, o_2, a_2, \ldots)$ with image observations $o_t$ and action blocks $a_t$, an encoder $\enc$ maps each image to a latent vector while a predictor $\pred$ estimates the next latent from the current latent and action,
\begin{equation}
\cz{z_t} \;=\; \ub{\enc(o_t)}{encoder} ,
\qquad\qquad
\cf{\hat z_{t+1}} \;=\; \ub{\pred(\cz{z_t},\, a_t,\, \cf{\fwd})}{predictor} .
\label{eq:model}
\end{equation}
Here $\cf{\fwd}$ denotes the forward temporal direction used in the original model. Specifically, the encoder is a small vision transformer~\citep{dosovitskiy2021vit}, whereas the predictor is a transformer conditioned on actions via adaptive layer normalization~\citep{peebles2023dit} taking up to two preceding latents as context (omitted for readability).

\paragraph{Training} Encoder and predictor are trained jointly so that forward predictions match encoded next observations, paired with SIGReg~\citep{balestriero2025lejepa}, a regularizer $\Lsig$ encouraging isotropic Gaussian batch latents to prevent collapse,
\begin{equation}
\mathcal{L}_{\mathrm{LeWM}} \;=\; \Lf \;+\; \lambda\, \ub{\Lsig}{keeps latents\\spread out} ,
\qquad\qquad
\Lf \;=\; \mathbb{E}_t \, \bigl\| \, \cf{\hat z_{t+1}} \;-\; \cz{z_{t+1}} \bigr\|_2^2 .
\label{eq:lewm}
\end{equation}

\paragraph{Forward planning} Given a goal image $o_g$ with latent $\cg{z_g} = \enc(o_g)$, the planner rolls out candidate sequences of $H$ action blocks from $\cz{z_t}$ and selects the sequence minimizing normalized latent distance to the goal,
\begin{equation}
a_{1:H}^{\star} \;=\; \arg\min_{a_{1:H}} \; d\bigl(\cf{\hat z_H},\, \cg{z_g}\bigr) ,
\qquad
\cf{\hat z_h} \;=\; \pred(\cf{\hat z_{h-1}},\, a_h,\, \cf{\fwd}) ,
\quad \cf{\hat z_0} = \cz{z_t} ,
\qquad
d(x, y) \;=\; \tfrac{1}{s}\, \| x - y \|_2 .
\label{eq:plan}
\end{equation}
The step scale $s$ is the 0.9 quantile of distances between consecutive dataset latents so that $d(x, y) = 1$ matches roughly one action block in every environment. Optimization runs the cross-entropy method~\citep{rubinstein2004cem} over Gaussian action distributions, executing only the first action block before replanning.

\section{Method}
\label{sec:method}

\begin{figure}[tb]
\centering
\resizebox{0.92\linewidth}{!}{
\begin{tikzpicture}[
  font=\sffamily\footnotesize,
  line width=0.8pt,
  img/.style={draw=figline, rounded corners=2pt, fill=figgrey, minimum width=0.95cm, minimum height=0.95cm, inner sep=1pt},
  box/.style={draw=figline, rounded corners=3pt, minimum width=1.75cm, minimum height=0.7cm, align=center, inner sep=2pt},
  lat/.style={draw=figline, circle, fill=figblue, minimum size=0.78cm, inner sep=0pt},
  plat/.style={draw=figline, circle, dashed, minimum size=0.78cm, inner sep=0pt},
  arr/.style={-{Stealth[length=4.5pt,width=4pt]}, draw=figline, line width=0.8pt},
  loss/.style={{Stealth[length=3.5pt,width=3pt]}-{Stealth[length=3.5pt,width=3pt]}, draw=figline!60, dashed, line width=0.7pt},
  lab/.style={font=\sffamily\scriptsize, text=figline, inner sep=1.5pt},
  ptitle/.style={font=\sffamily\bfseries\small, text=figline},
  panel/.style={rounded corners=8pt, line width=1.0pt, draw=figline!80},
  pt/.style={circle, draw=figline, line width=0.6pt, minimum size=0.42cm, inner sep=0pt, font=\sffamily\tiny},
  fro/.style={arr, draw=eqf, line width=0.9pt},
  bro/.style={arr, draw=eqb, line width=0.9pt},
]
\def\yb{-0.8}\def\yt{5.55}
\begin{scope}[xshift=0.15cm]
\node[img] (o1) at (0,0) {$o_t$};
\node[img] (o2) at (5.6,0) {$o_{t+1}$};
\node[box, fill=figgreen, minimum width=7.35cm] (E) at (2.8,1.25) {Encoder};
\coordinate (e1) at (0,1.6); \coordinate (e2) at (5.6,1.6);
\node[lat] (z1) at (0,2.5) {$z_t$};
\node[lat] (z2) at (5.6,2.5) {$z_{t+1}$};
\node[plat, fill=figpurple!35] (zb) at (0,4.45) {$\tilde z_{t}$};
\node[plat, fill=figorangebg] (zf) at (5.6,4.45) {$\hat z_{t+1}$};
\node[box, minimum width=2.0cm, minimum height=0.85cm, left color=figorange, right color=figpurple] (P) at (2.8,3.45) {Predictor};
\node[lab] (a) at (2.8,1.95) {action $a_t$};
\node[lab, align=center] (dir) at (2.8,4.65) {direction};
\draw[arr] (o1) -- (o1 |- E.south); \draw[arr] (o2) -- (o2 |- E.south);
\draw[arr] (e1) -- (z1); \draw[arr] (e2) -- (z2);
\draw[arr] (a) -- (P);
\draw[arr] (dir) -- (P);
\draw[fro] (z1.north east) -- node[lab, below=1pt, sloped, text=eqf, pos=0.5] {forward} ($(P.west)+(0,-0.2)$);
\draw[fro] ($(P.east)+(0,0.2)$) -- (zf.south west);
\draw[bro] (z2.north west) -- node[lab, below=1pt, sloped, text=eqb, pos=0.5] {backward} ($(P.east)+(0,-0.2)$);
\draw[bro] ($(P.west)+(0,0.2)$) -- (zb.south east);
\draw[loss] (zb) -- node[lab, left=1pt, align=right] {backward\\loss} (z1);
\draw[loss] (zf) -- node[lab, right=1pt, align=left] {forward\\loss} (z2);
\end{scope}
\begin{scope}[xshift=7.55cm]
  \node[lab, align=center, text=figline!75] at (2.5,4.62) {does one step forward undo\\the step backward?};
  \draw[figline!55, dashed, line width=0.7pt, fill=figgreen!25] (3.55,3.45) circle (0.55);
  \node[pt, fill=figpurple] (p1) at (3.55,3.45) {};
  \node[pt, fill=figpurple] (q1) at (0.75,3.45) {};
  \node[lab, above=7pt of p1] {$\tilde z_{j-1}$};
  \node[lab, above=1pt of q1] {$\tilde z_{j}$};
  \draw[bro] (p1) to[bend right=28] node[lab, above, text=eqb] {1. backward} (q1);
  \draw[fro] (q1) to[bend right=28] node[lab, below, text=eqf] {2. forward} ($(p1)+(-0.22,-0.28)$);
  \node[lab, anchor=north, align=center] at (3.55,2.8) {\textcolor{eqg!80!black}{\large$\checkmark$}\,lands inside,\\kept as subgoal};
  \draw[figline!55, dashed, line width=0.7pt, fill=figgreen!25] (3.55,1.1) circle (0.55);
  \node[pt, fill=figpurple] (p2) at (3.55,1.1) {};
  \node[pt, fill=white, draw=figline!50] (q2) at (0.75,1.1) {};
  \node[lab, above=7pt of p2] {$\tilde z_{j-1}$};
  \node[lab, above=1pt of q2] {$\tilde z_{j}$};
  \draw[bro] (p2) to[bend right=28] node[lab, above, text=eqb] {1. backward} (q2);
  \draw[fro] (q2) to[bend right=40] node[lab, below=1pt, text=eqf, pos=0.6] {2. forward} ($(p2)+(-0.75,-0.95)$);
  \node[lab, anchor=north, align=center] at (3.75,-0.05) {\textcolor{tabneg}{\large$\times$}\,lands outside,\\discarded};
  \draw[figline!55, line width=0.5pt] (p2.east) -- node[lab, below, pos=0.55] {$\delta$} ($(p2)+(0.55,0)$);
\end{scope}
\begin{scope}[xshift=12.75cm]
  \node[star, star points=5, star point ratio=2.2, draw=figline, fill=figgreen, minimum size=0.55cm, inner sep=0pt] (g) at (4.9,3.05) {};
  \node[lab, above=1pt of g] {goal};
  \node[pt, fill=figpurple] (s1) at (3.75,3.6) {};
  \node[pt, fill=figpurple] (s2) at (2.6,3.85) {};
  \node[pt, fill=figpurple] (s3) at (1.45,3.6) {};
  \draw[bro] (g) -- (s1); \draw[bro] (s1) -- (s2); \draw[bro] (s2) -- (s3);
  \node[lab, above=1pt of s1] {$1$}; \node[lab, above=1pt of s2] {$2$}; \node[lab, above=1pt of s3] {$3$};
  \node[lab, text=eqb, anchor=south, align=center] at (2.6,4.3) {subgoals, with the number of\\steps left to the goal};
  \node[circle, draw=figline, fill=figorange, minimum size=0.38cm, inner sep=0pt] (s) at (0.35,0.95) {};
  \node[lab, below=1pt of s] {start};
  \node[pt, fill=figorangebg, dashed] (e) at (2.45,2.1) {};
  \node[lab, anchor=east, align=right] at ($(e.west)+(-0.05,0.25)$) {end of an\\imagined path};
  \draw[fro] (s) to[bend left=12] (e);
  \node[lab, text=eqf, anchor=north west] at (1.05,1.30) {forward search};
  \draw[figline!60, dashed, line width=0.7pt] (e) -- node[lab, right, pos=0.45] {distance $+\,2\alpha$} (s2);
  \draw[figline!60, dashed, line width=0.7pt] (e) -- node[lab, below, sloped] {distance} (g);
  \node[lab, align=center, fill=white, rounded corners=2pt, draw=figline!30] at (3.6,0.45) {cost $=$ smallest of these values,\\with $\alpha$ for each step left};
\end{scope}
\begin{scope}[on background layer]
  \draw[panel, fill=figgreybg] (-1.45,\yb) rectangle (7.35,\yt);
  \draw[panel, fill=figorangebg!60] (7.55,\yb) rectangle (12.55,\yt);
  \draw[panel, fill=white] (12.75,\yb) rectangle (18.35,\yt);
\end{scope}
\node[ptitle, anchor=north] at (2.95,\yt-0.08) {(a) Training in both directions};
\node[ptitle, anchor=north] at (10.05,\yt-0.08) {(b) Checking each step};
\node[ptitle, anchor=north] at (15.55,\yt-0.08) {(c) Scoring an imagined path};
\end{tikzpicture}}
\caption{\textbf{Overview of \name.} (a)~A single predictor learns forward and backward transitions via learned direction embeddings. (b)~An optional forward consistency check tests whether one forward step returns close to the preceding state. (c)~The forward planner scores endpoints by distance to the goal or to the nearest kept subgoal plus a step penalty.}
\label{fig:overview}
\end{figure}
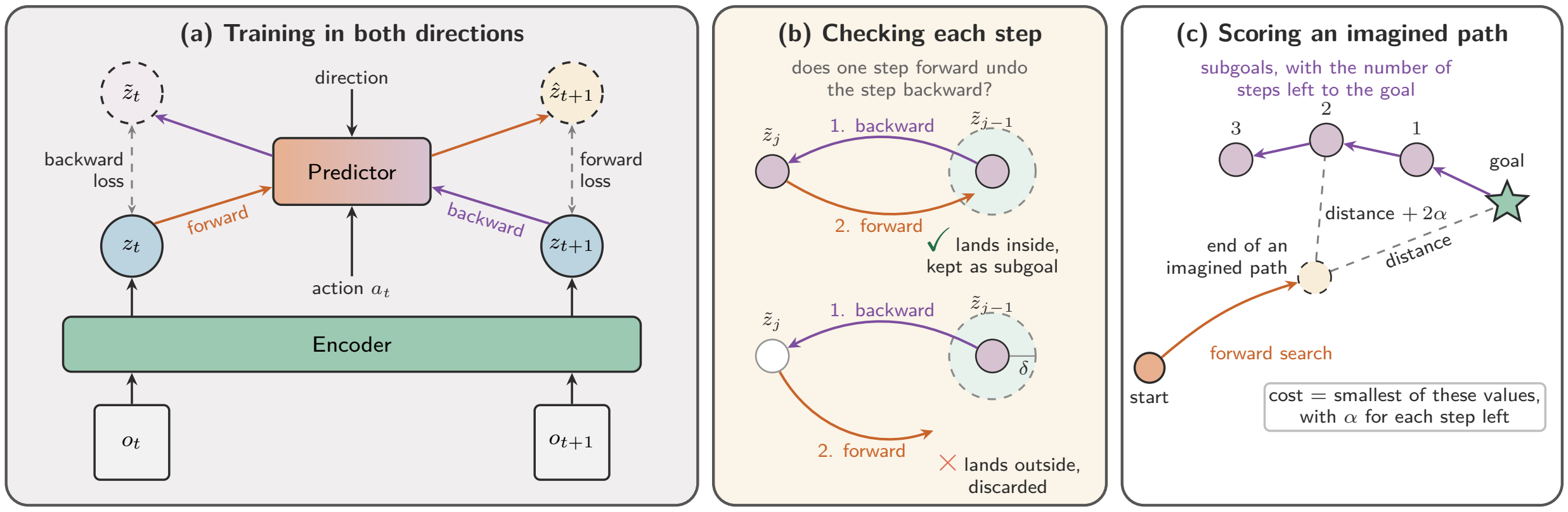

We train a latent world model in both directions of time so that backward rollouts from the goal supply intermediate subgoals for an unchanged forward planner (\cref{fig:overview}).

\subsection{Training in both directions}
\label{sec:s-backward}

Alongside predicting $\cz{z_{t+1}}$ from $\cz{z_t}$, the predictor estimates the preceding latent $\cz{z_t}$ from the following latent $\cz{z_{t+1}}$ and action $a_t$, minimizing both losses jointly with SIGReg,
\begin{equation}
\cb{\tilde z_t} \;=\; \pred(\cz{z_{t+1}},\, a_t,\, \ub{\cb{\bwd}}{backward}) ,
\qquad
\Lb \;=\; \mathbb{E}_t \, \bigl\| \, \cb{\tilde z_t} \;-\; \cz{z_t} \bigr\|_2^2 ,
\qquad
\mathcal{L} \;=\; \Lf \;+\; \Lb \;+\; \lambda\, \Lsig .
\label{eq:lb}
\end{equation}
We mark backward predictions with a tilde while keeping a hat for forward predictions, reversing the temporal context window during backward prediction. Both directions share every predictor weight, whereas $\cf{\fwd}$ and $\cb{\bwd}$ represent two learned direction embeddings added to the action embedding. Each training step therefore adds one predictor pass while the encoder processes every image once. Both prediction losses receive equal weight, while \cref{app:setup} details all training hyperparameters.

\subsection{Planning with backward subgoals}
\label{sec:s-planning}

When the goal lies beyond the forward horizon, we generate reachable intermediate targets directly from the goal in three steps (\cref{alg:plan}).

\begin{figure}[tb]
\begin{minipage}[c]{0.655\textwidth}
\begin{lstlisting}[style=plan]
def plan(start, goal):  # latents of both images
    subgoals = []
    for _ in range(num_rollouts):  # Steps 1 and 2
        state = goal
        for steps_left in range(1, backward_horizon + 1):
            action = random_action()
            before = predict_backward(state, action)
            check = predict_forward(before, action)
            if distance(check, state) > threshold:
                break  # forward check fails
            subgoals.append((before, steps_left))
            state = before
    return forward_search(start, goal, subgoals)  # Step 3
\end{lstlisting}
\end{minipage}\hfill
\begin{minipage}[c]{0.325\textwidth}
\caption{\textbf{Planning with backward subgoals.} The parameters \texttt{num\_rollouts}, \texttt{backward\_horizon} and \texttt{threshold} denote $M$, $H_b$ and $\delta$, whereas \texttt{forward\_search} executes the cross-entropy method under \cref{eq:cost}.}
\label{alg:plan}
\end{minipage}
\end{figure}

\paragraph{Step 1, imagining backward from the goal} Starting from $\cg{z_g}$, we roll out $M$ random action sequences of length $H_b$ backward in time,
\begin{equation}
\cb{\tilde z^k_j} \;=\; \pred\bigl(\cb{\tilde z^k_{j-1}},\, \tilde a^k_j,\, \cb{\bwd}\bigr) ,
\qquad j = 1, \ldots, H_b , \qquad k = 1, \ldots, M , \qquad
\ub{\cb{\tilde z^k_0} = \cg{z_g}}{start at\\the goal} .
\label{eq:bwdroll}
\end{equation}
Under the learned dynamics, an agent reaching $\cb{\tilde z^k_j}$ can reach the goal in $j$ action blocks by executing $\tilde a^k_j, \ldots, \tilde a^k_1$. Notably, $\cg{z_g}$ need not come from an observed frame, since a conditional flow-matching model~\citep{lipman2023flow} can synthesize the goal image from a task description prior to encoding (\cref{app:goals}).

\paragraph{Step 2, checking each step forward} Because random backward actions can yield invalid transitions (for example moving through a wall), we optionally check whether one forward step under the same action returns close to the preceding state, retaining $\cb{\tilde z^k_j}$ only if every step up to $j$ satisfies
\begin{equation}
\ub{d\Bigl(\, \cf{\pred\bigl(\cb{\tilde z^k_i},\, \tilde a^k_i,\, \fwd\bigr)} ,\; \cb{\tilde z^k_{i-1}} \Bigr)}{forward prediction from the\\imagined previous state} \;\le\; \delta
\qquad \text{for all } i \le j ,
\label{eq:filter}
\end{equation}
for a normalized threshold $\delta$. As analyzed in \cref{sec:s-ablations} and \cref{app:check}, this consistency check serves as an optional safeguard depending on environment ambiguity.

\paragraph{Step 3, planning forward towards the goal or a subgoal} The forward search of \cref{eq:plan} stays unchanged except for its cost, which scores an imagined endpoint $\cf{\hat z_H}$ by its distance to the goal or to any kept subgoal plus a linear penalty for remaining steps,
\begin{equation}
C(\cf{\hat z_H}) \;=\; \min \Bigl( \ub{d(\cf{\hat z_H}, \cg{z_g})}{distance to\\the goal} ,\;\; \min_{(j,k)\ \text{kept}} \; \ub{d(\cf{\hat z_H}, \cb{\tilde z^k_j})}{distance to\\a subgoal} \;+\; \ub{\alpha\, j}{penalty for the\\steps left} \Bigr) .
\label{eq:cost}
\end{equation}
Once any sampled forward sequence ends within half a step of the goal, we minimize only direct goal distance so that the agent commits cleanly to a reachable target. Subgoals stay fixed throughout the forward iterations and are regenerated whenever the agent replans.

\paragraph{Computational cost} Generating and checking the backward rollouts takes $2 M H_b$ predictor calls per search, a small fraction of forward optimization. Whenever stored observations are available, an observation graph~\citep{eysenbach2019sorb} can supply subgoals where a path to the goal exists while backward rollouts supply subgoals elsewhere (\cref{app:unseen}).

\subsection{Adding a backward predictor to a frozen model}
\label{sec:s-posthoc}

Existing forward-only world models can use the same planner without retraining. We encode the offline dataset once with the frozen encoder and train a separate predictor of the same architecture on $\Lb$. Because the encoder and forward predictor stay frozen, forward planning yields identical trajectories to the original model while cleanly isolating the effect of bidirectional planning from any latent-space shift.

\subsection{Hierarchical planning and tree search}
\label{sec:s-multi}
\label{sec:s-tree}

Because single-step rollouts span only one action block per step, we extend backward subgoals to longer horizons in two complementary ways.

\paragraph{Hierarchical planning} Bidirectional planning applies directly whenever dynamics are modeled across multiple temporal levels. Given a pretrained hierarchical world model such as three-level H-JEPA~\citep{zhang2026hjepa}, we keep all original weights frozen, fit a single backward predictor to the coarsest top-level latents and apply backward subgoals directly at that level while leaving lower levels unchanged (\cref{app:setup,app:planner}). Starting from a flat model such as \name{}, we can similarly build a two-level hierarchical \nameshort{} by training one additional coarse bidirectional predictor on the frozen latents that skips $k$ action blocks given their concatenated actions. At the upper level, we plan with coarse backward subgoals to choose a waypoint $k$ blocks ahead, while at the lower level we plan towards that waypoint using fine-grained backward subgoals so that both levels plan bidirectionally (\cref{app:twolevel}).

\paragraph{Bidirectional tree search} When a larger budget is allocated once at episode start, a bidirectional tree search modeled on RRT-Connect~\citep{kuffner2000rrtconnect} can replace random rollouts by expanding forward and backward trees towards each other using an additional small network that proposes backward actions (\cref{app:tree}).

\section{Experiments}
\label{sec:experiments}

We evaluate \name{} across flat, frozen and hierarchical world models against forward planners receiving at least as many predictor calls.

\subsection{Experimental setup}
\label{sec:s-setup}

\paragraph{Environments} We evaluate on all four environments of LeWorldModel~\citep{maes2026lewm} with their official datasets (Two-Room doorway navigation, PushT block pushing~\citealp{chi2023diffusionpolicy}, Reacher two-link manipulation~\citealp{tassa2018dmc} and Cube manipulation~\citealp{park2025ogbench}), nine-room mazes with multi-door paths and pretrained H-JEPA in Four-Room and visual AntMaze~\citep{park2025ogbench,zhang2026hjepa}.

\paragraph{Training} Every LeWorldModel run uses the original architecture, hyperparameters and ten-epoch schedule, with \name{} adding $\Lb$. We train every model with three random seeds and report means and standard deviations throughout. \cref{app:setup} lists all hyperparameters, the shorter maze schedule and H-JEPA training details.

\paragraph{Evaluation} Each episode begins from a dataset observation while the goal lies a fixed number of environment steps ahead (25 in LeWorldModel, versus 50 to 100 steps for distant goals with twice as many execution steps allowed, following~\citealp{oved2026shorthopslongplans,you2026latentworldmodelsplan}) across the same 200 episodes. In the nine-room mazes, start and goal locations are sampled uniformly from free space and grouped by shortest room distance.

\begin{table}[tb]
\centering
\caption{\textbf{Distant-goal success rate (\%).} Predictions count calls per search for goals 50 steps ahead in PushT and Cube, 75 in Two-Room and 100 in Reacher.}
\label{tab:main}
\footnotesize
\setlength{\tabcolsep}{5pt}
\vlinetabs
\begin{adjustbox}{max width=\textwidth}
\begin{tabular}{@{\hspace{3pt}}l c cccc}
\toprule
\tmark{m1L}Planner & Predictions & PushT & Two-Room & Reacher & \multicolumn{1}{c@{\tmark{m1R}\hspace{\tabcolsep}}}{Cube} \\
\midrule
\multicolumn{6}{@{\hspace{3pt}}l}{\textit{Forward training (LeWorldModel)}} \\
Official planner & 45\,000 & \pmstd{46.5}{1.8} & \pmstd{37.3}{1.6} & \pmstd{47.8}{1.4} & \pmstd{49.0}{0.5} \\
\quad with more samples & 95\,250 & \pmstd{48.0}{1.8} & \pmstd{41.2}{2.1} & \pmstd{48.5}{3.5} & \pmstd{53.3}{2.3} \\
\quad with a longer horizon & 95\,400 & \pmstd{50.0}{3.0} & \pmstd{44.7}{0.8} & \pmstd{47.5}{2.6} & \pmstd{51.5}{1.3} \\
\midrule
\multicolumn{6}{@{\hspace{3pt}}l}{\textit{Training in both directions (\name)}} \\
Official planner & 45\,000 & \pmstd{45.7}{0.6} & \pmstd{51.8}{2.9} & \pmstd{45.0}{5.4} & \pmstd{51.0}{2.3} \\
\quad with more samples & 95\,250 & \pmstd{45.5}{0.5} & \pmstd{58.0}{4.4} & \pmstd{53.7}{5.5} & \pmstd{54.8}{0.8} \\
\quad with a longer horizon & 95\,400 & \pmstd{51.3}{2.8} & \pmstd{59.8}{2.8} & \pmstd{52.2}{8.1} & \pmstd{53.3}{1.3} \\
\rowcolor{black!10}\tmtop{mainA}Backward subgoals & 95\,120 & \best{\pmstd{68.0}{1.3}} & \best{\pmstd{82.7}{1.5}} & \best{\pmstd{59.5}{5.3}} & \best{\pmstd{56.2}{0.8}}\tmbot{mainB} \\
 
\bottomrule
\end{tabular}%
\end{adjustbox}
\end{table}

\paragraph{Planners} The official planner samples 300 sequences of five blocks over 30 iterations (45\,000 predictions per search). Backward subgoals use 600 forward sequences and 512 five-block backward rollouts (95\,120 predictions including the check). We compare against two compute-matched forward baselines receiving at least as many predictions, either sampling 635 sequences (95\,250 predictions) or doubling the horizon to ten blocks with 318 sequences (95\,400 predictions) and scoring the minimum penalized distance along the second half of each rollout (\cref{app:planner}).

\subsection{Distant goals and frozen world models}
\label{sec:s-main}
\label{sec:s-frozen}
\label{sec:s-maze}

\paragraph{Distant goals in LeWorldModel} As reported in \cref{tab:main}, the official forward planner solves fewer than half of the distant goals in every environment (46.5\% in PushT, 37.3\% in Two-Room). Bidirectional training alone yields 45.7\% in PushT, confirming that forward search is the main bottleneck. Doubling forward compute adds at most six percentage points in PushT and eight in Two-Room. By contrast, backward subgoals lift the same \name{} checkpoints to 68.0\% in PushT (+22.3 over official, +16.7 over the best forward baseline) and 82.7\% in Two-Room (+30.9 over official, +22.9 over the best forward baseline), maintaining their lead when halving or doubling compute (\cref{app:scaling}) with wall-clock latency within 1\% of forward sampling (\cref{tab:latency}). In Reacher, backward subgoals reach 59.5\% versus 53.7\% for the strongest forward baseline. In Cube, the gain is smallest at 56.2\% versus 54.8\%, staying modest both without the check (57.7\%) and at 100-step goals (\cref{app:check}).

\begin{figure}[tb]
\centering
\includegraphics[width=0.90\textwidth]{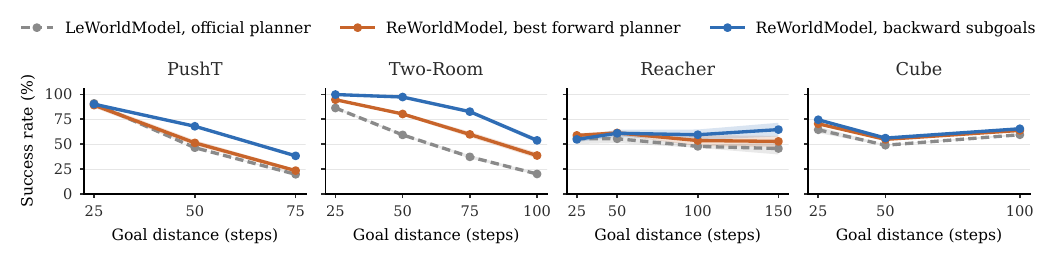}
\caption{\textbf{Success rate across goal distances.} The forward curve shows the better compute-matched forward baseline at each distance, with shaded standard deviations.}
\label{fig:distance}
\end{figure}

\begin{figure}[tb]
\centering
\includegraphics[width=0.90\textwidth]{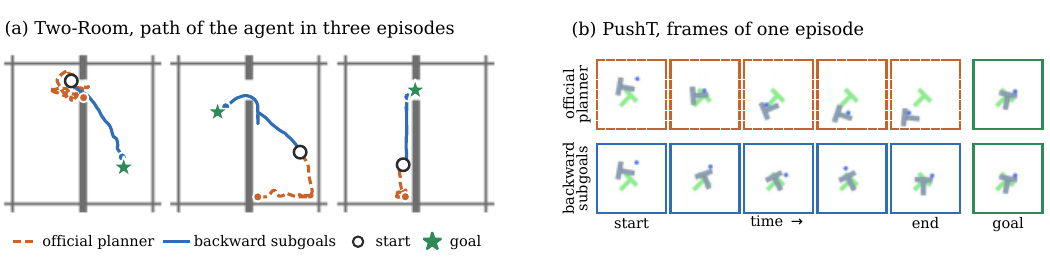}
\caption{\textbf{Qualitative distant-goal episodes using the same bidirectional model.} (a)~In Two-Room, the official planner stays in the starting room whereas backward subgoals guide the agent through the door. (b)~In PushT, backward subgoals align the block cleanly.}
\label{fig:qual}
\end{figure}

As shown in \cref{fig:distance}, backward subgoals and compute-matched forward planning stay within roughly five points at 25 steps, whereas the gap widens sharply with distance in PushT and Two-Room. In Reacher, backward subgoals exceed forward planning from 100 steps onwards, while Cube gains remain small at every distance. Qualitative rollouts in \cref{fig:qual} illustrate the underlying mechanism in both environments. In Two-Room, forward rollouts seldom reach the doorway so the official planner stays trapped in the starting room, whereas backward subgoals guide the agent through the doorway. In PushT, the agent avoids pushing the block away from the target pose and aligns it cleanly.

\begin{table}[tb]
\begin{minipage}[t]{0.49\textwidth}
\centering
\caption{\textbf{Nearby goals.} Official-planner success rate (\%) for goals 25 steps ahead.}
\label{tab:short}
\footnotesize
\setlength{\tabcolsep}{4pt}
\vlinetabs
\begin{adjustbox}{max width=\linewidth}
\begin{tabular}{@{\hspace{3pt}}l cccc}
\toprule
Training & PushT & Two-Room & Reacher & Cube \\
\midrule
Forward (LeWorldModel) & \pmstd{91.0}{2.3} & \pmstd{86.3}{1.0} & \pmstd{55.7}{5.5} & \pmstd{64.5}{3.3} \\
\rowcolor{black!10}Both directions (\name) & \pmstd{87.5}{2.6} & \pmstd{90.3}{1.0} & \pmstd{55.2}{0.6} & \pmstd{67.3}{1.6} \\
 
\bottomrule
\end{tabular}
\end{adjustbox}
\end{minipage}\hfill
\begin{minipage}[t]{0.48\textwidth}
\centering
\caption{\textbf{Frozen LeWorldModel.} Distant-goal success rate (\%) with a post-hoc backward predictor. \cref{tab:main} reports Cube.}
\label{tab:posthoc}
\footnotesize
\setlength{\tabcolsep}{4pt}
\vlinetabs
\begin{adjustbox}{max width=\linewidth}
\begin{tabular}{@{\hspace{3pt}}l ccc}
\toprule
Model and planner & PushT & Two-Room & Reacher \\
\midrule
Frozen model, official planner & \pmstd{46.5}{1.8} & \pmstd{37.3}{1.6} & \pmstd{47.8}{1.4} \\
Frozen model, more samples & \pmstd{48.0}{1.8} & \pmstd{41.2}{2.1} & \pmstd{48.5}{3.5} \\
Frozen model, longer horizon & \pmstd{50.0}{3.0} & \pmstd{44.7}{0.8} & \pmstd{47.5}{2.6} \\
\rowcolor{black!10}Frozen model, backward subgoals & \pmstd{66.7}{1.5} & \pmstd{74.3}{4.8} & \pmstd{59.8}{8.3} \\
\midrule
Joint training, backward subgoals & \pmstd{68.0}{1.3} & \pmstd{82.7}{1.5} & \pmstd{59.5}{5.3} \\
 
\bottomrule
\end{tabular}
\end{adjustbox}
\end{minipage}
\end{table}

\paragraph{Nearby goals} At 25 steps (\cref{tab:short}), forward and bidirectional models stay within four points under the official planner (91.0\% versus 87.5\% in PushT, 86.3\% versus 90.3\% in Two-Room, 64.5\% versus 67.3\% in Cube), confirming that adding $\Lb$ preserves short-horizon accuracy.

\paragraph{Frozen world models} Fitting a separate backward predictor to frozen forward-only LeWorldModel checkpoints (\cref{tab:posthoc}, focusing on PushT, Two-Room and Reacher given the small Cube gain in \cref{tab:main}) lifts success from 46.5\% to 66.7\% in PushT, from 37.3\% to 74.3\% in Two-Room and from 47.8\% to 59.8\% in Reacher, well above every compute-matched forward baseline. Because PushT and Reacher nearly match joint training, bidirectional planning accounts for most of the gain whereas joint training requires maintaining only one predictor.

\begin{table}[tb]
\begin{minipage}[t]{0.485\textwidth}
\centering
\caption{\textbf{Nine-room maze.} Success rate (\%) by room distance, with 40\,960 extra episode-start predictions in the lower block.}
\label{tab:maze}\label{tab:treeshort}
\footnotesize
\setlength{\tabcolsep}{4pt}
\vlinetabs
\begin{adjustbox}{max width=\linewidth}
\begin{tabular}{@{\hspace{3pt}}l ccc}
\toprule
Planner & Two rooms & Three rooms & Four or more \\
\midrule
Forward planning & \pmstd{55.0}{5.2} & \pmstd{22.3}{4.6} & \pmstd{7.0}{1.7} \\
\quad with twice as many samples & \pmstd{64.3}{2.1} & \pmstd{29.0}{4.4} & \pmstd{6.3}{2.9} \\
\rowcolor{black!10}Backward subgoals & \best{\pmstd{94.7}{2.1}} & \best{\pmstd{59.0}{1.7}} & \best{\pmstd{10.7}{4.2}} \\
\midrule
\multicolumn{4}{@{\hspace{3pt}}l}{\emph{Larger budget at the start of an episode}} \\
Forward planning & \pmstd{57.0}{4.4} & \pmstd{25.0}{4.6} & \pmstd{5.0}{2.6} \\
Backward subgoals & \pmstd{94.0}{2.6} & \pmstd{58.3}{1.2} & \pmstd{12.7}{4.0} \\
Tree search & \best{\pmstd{97.3}{1.5}} & \best{\pmstd{69.3}{1.5}} & \best{\pmstd{15.0}{6.6}} \\
 
\bottomrule
\end{tabular}
\end{adjustbox}
\end{minipage}\hfill
\begin{minipage}[t]{0.485\textwidth}
\centering
\caption{\textbf{Stored observations.} Success rate (\%) in seen and unseen nine-room mazes by room distance.}
\label{tab:graphshort}
\footnotesize
\setlength{\tabcolsep}{4pt}
\vlinetabs
\begin{adjustbox}{max width=\linewidth}
\begin{tabular}{@{\hspace{3pt}}l ccc}
\toprule
Planner & Two rooms & Three rooms & Four or more \\
\midrule
\multicolumn{4}{@{\hspace{3pt}}l}{\emph{Maze seen during training}} \\
\rowcolor{black!10}Backward subgoals & \pmstd{94.7}{2.1} & \pmstd{59.0}{1.7} & \pmstd{10.7}{4.2} \\
Graph (16 sequences) & \pmstd{93.3}{2.3} & \pmstd{81.0}{2.6} & \pmstd{26.7}{9.7} \\
\midrule
\multicolumn{4}{@{\hspace{3pt}}l}{\emph{Unseen mazes}} \\
Forward planning & \pmstd{49.7}{1.6} & \pmstd{11.8}{4.7} & \pmstd{3.8}{1.6} \\
\rowcolor{black!10}Backward subgoals & \pmstd{78.5}{2.6} & \pmstd{30.2}{2.8} & \pmstd{5.9}{1.6} \\
Graph (256, other mazes) & \pmstd{79.2}{2.1} & \pmstd{32.6}{1.6} & \pmstd{3.8}{0.6} \\
\quad with backward subgoals & \pmstd{77.8}{1.2} & \pmstd{32.3}{2.1} & \pmstd{3.1}{1.0} \\
Graph (4, same maze) & \pmstd{53.1}{2.1} & \pmstd{23.6}{4.2} & \pmstd{6.3}{2.8} \\
\quad with backward subgoals & \pmstd{77.4}{1.6} & \pmstd{30.2}{0.0} & \pmstd{5.2}{3.6} \\
Graph (16, same maze) & \pmstd{84.7}{2.4} & \pmstd{55.6}{1.6} & \pmstd{16.7}{1.0} \\
\quad with backward subgoals & \pmstd{87.8}{1.6} & \pmstd{53.8}{2.4} & \pmstd{11.8}{1.6} \\
 
\bottomrule
\end{tabular}
\end{adjustbox}
\end{minipage}
\end{table}

\paragraph{Larger nine-room mazes and tree search} In the nine-room maze (\cref{tab:maze}), forward planning reaches 55.0\% at two rooms and 22.3\% at three rooms (64.3\% and 29.0\% with twice as many samples). Backward subgoals lift success to 94.7\% (+30.4 points) and 59.0\% (+30.0 points). Given 40\,960 extra predictions at episode start, bidirectional tree search (\cref{sec:s-tree}) raises three-room success further from 58.3\% to 69.3\% (+44.3 points over forward planning, \cref{app:tree}), whereas all single-scale planners remain low at four or more rooms (10.7\% to 15.0\%).

\subsection{Comparison and combination with stored observations}
\label{sec:s-graph}

Graph search over stored observations~\citep{eysenbach2019sorb,oved2026shorthopslongplans} provides an alternative source of subgoals when trajectories of the test map exist (\cref{tab:graphshort}). In the single seen maze, 16 stored sequences surpass backward subgoals at three rooms (81.0\% versus 59.0\%) and four or more rooms (26.7\% versus 10.7\%, \cref{app:graph}). On 24 unseen layouts after training on 168 layouts (\cref{app:unseen}), however, buffer-free backward subgoals lift success over forward planning from 49.7\% to 78.5\% at two rooms and from 11.8\% to 30.2\% at three rooms, matching 256 trajectories from unrelated training mazes (79.2\% and 32.6\%) because unrelated paths cross absent doors. Combining both sources by querying the graph whenever a path to the goal starts near the current state while falling back to backward subgoals lifts sparse four-sequence test-maze graphs from 53.1\% to 77.4\% at two rooms (and 23.6\% to 30.2\% at three rooms) while matching dense 16-sequence graphs (87.8\% versus 84.7\%).

\subsection{Irreversible dynamics, stochasticity and generated goals}
\label{sec:s-assumptions}

\begin{table}[tb]
\begin{minipage}[t]{0.49\textwidth}
\centering
\caption{\textbf{One-way-door maze.} Success rate (\%) by room distance for learned backward rollouts versus negated-action forward rollouts.}
\label{tab:oneway}
\footnotesize
\setlength{\tabcolsep}{4pt}
\vlinetabs
\begin{adjustbox}{max width=\linewidth}
\begin{tabular}{@{\hspace{3pt}}l ccc}
\toprule
Planner & Two rooms & Three rooms & Four or more \\
\midrule
Forward planning & \pmstd{51.0}{4.6} & \pmstd{11.7}{3.8} & \pmstd{9.0}{1.7} \\
\quad with twice as many samples & \pmstd{59.0}{7.0} & \pmstd{12.3}{4.2} & \pmstd{8.7}{0.6} \\
\rowcolor{black!10}Backward subgoals & \best{\pmstd{94.3}{1.5}} & \best{\pmstd{57.3}{3.2}} & \best{\pmstd{18.7}{0.6}} \\
\quad without the forward check & \pmstd{93.0}{2.6} & \pmstd{53.0}{7.2} & \pmstd{17.0}{2.6} \\
\midrule
\multicolumn{4}{@{\hspace{3pt}}l}{\emph{Forward predictor with negated actions}} \\
Backward subgoals & \pmstd{76.7}{5.0} & \pmstd{27.3}{1.5} & \pmstd{7.7}{2.9} \\
\quad without the forward check & \pmstd{81.0}{6.2} & \pmstd{27.7}{1.5} & \pmstd{9.7}{1.2} \\
 
\bottomrule
\end{tabular}
\end{adjustbox}
\end{minipage}\hfill
\begin{minipage}[t]{0.48\textwidth}
\centering
\caption{\textbf{Generated goals.} Distant-goal success rate (\%) using observed or flow-matching generated goal images.}
\label{tab:imaginedshort}
\footnotesize
\setlength{\tabcolsep}{4pt}
\vlinetabs
\begin{adjustbox}{max width=\linewidth}
\begin{tabular}{@{\hspace{3pt}}ll cc}
\toprule
Environment & Goal & Best forward & Backward subgoals \\
\midrule
Two-Room & Image & \pmstd{59.2}{1.0} & \best{\pmstd{82.7}{2.1}} \\
 & Generated & \pmstd{57.8}{2.8} & \best{\pmstd{82.0}{2.2}} \\
\midrule
PushT, block only & Image & \pmstd{61.3}{2.8} & \best{\pmstd{81.3}{2.5}} \\
 & Generated & \pmstd{57.0}{1.8} & \best{\pmstd{78.3}{3.3}} \\
 
\bottomrule
\end{tabular}
\end{adjustbox}
\end{minipage}
\end{table}

\paragraph{Irreversible one-way doors} To test whether backward planning requires reversible dynamics, we construct a nine-room maze in which the eight outer doors allow passage in only one direction while the rendered images provide no visual cue of door directionality (\cref{app:oneway}). As reported in \cref{tab:oneway}, backward subgoals maintain a large margin at every distance, reaching 94.3\% at two rooms, 57.3\% at three rooms and 18.7\% at four or more rooms versus 59.0\%, 12.3\% and 8.7\% for the stronger forward baseline (+45.0 points at three rooms, with fewer total predictions per episode in \cref{tab:onewaycost}). Replacing the learned backward predictor with negated-action forward rollouts drops three-room success from 57.3\% to 27.3\%, demonstrating that learning directed backward transitions from data is essential. Although both predictors occasionally err against a one-way door and share those errors across the check, most imagined backward steps respect the directed doors (\cref{app:oneway}).

\paragraph{Stochastic dynamics} Because distinct preceding states can lead to the same next state under stochasticity, a deterministic backward predictor tends towards their average. Across two stochastic nine-room mazes (\cref{app:noise}), backward subgoals remain far ahead under Gaussian action noise ($\sigma = 0.5$ and $1.0$), reaching 88.7\% and 96.3\% at three rooms versus 46.3\% and 57.3\% forward. Under unobservable random sideways drift, backward subgoals still gain 9.7 points at two rooms (67.0\% versus 57.3\%) and 22.0 points at three rooms (45.7\% versus 23.7\%), while applying the forward check substantially helps by filtering averaged predictions (\cref{app:check}). A conditional latent-variable backward predictor halved single-step error under Gaussian noise without consistently improving planning success (\cref{app:noise}).

\paragraph{Generated and perturbed goals} When tasks are specified abstractly instead of via recorded images, conditional flow-matching models~\citep{lipman2023flow} synthesizing goal images from the current observation and task specification preserve almost the full margin (\cref{tab:imaginedshort} and \cref{app:goals}). Backward subgoals achieve 82.0\% on generated goals versus 82.7\% on observed goals in Two-Room and 78.3\% versus 81.3\% on PushT block alignment, staying over 20 points ahead of the strongest forward baseline. Systematic perturbations of the goal latent remain benign up to half a step length ($\eta = 0.5$), whereas perturbations reaching one full step ($\eta = 1.0$) remove the planning advantage (\cref{tab:noisygoal}).

\subsection{Hierarchical planning}
\label{sec:s-hier}

\begin{table}[tb]
\centering
\caption{\textbf{Pretrained H-JEPA (three levels).} Mean predictions per episode (millions) and success rate (\%) in Four-Room and visual AntMaze.}
\label{tab:hjepa}
\footnotesize
\setlength{\tabcolsep}{5pt}
\vlinetabs
\begin{tabular}{@{\hspace{3pt}}l cc cc cc}
\toprule
 & \multicolumn{2}{c}{Four-Room} & \multicolumn{2}{c}{AntMaze, distance 3} & \multicolumn{2}{c}{AntMaze, distance 5} \\
\cmidrule(lr){2-3}\cmidrule(lr){4-5}\cmidrule(lr){6-7}
Planner & Predictions & Success & Predictions & Success & Predictions & Success \\
\midrule
Official planner & 1.48 & \pmstd{58.2}{9.2} & 2.02 & \pmstd{60.7}{7.1} & 3.36 & \pmstd{21.3}{0.3} \\
\quad with more samples & 1.68 & \pmstd{57.3}{6.3} & 2.37 & \pmstd{63.8}{2.9} & 3.90 & \pmstd{21.8}{1.2} \\
\midrule
\rowcolor{black!10}Backward subgoals & 1.58 & \pmstd{\best{75.8}}{1.8} & 2.15 & \pmstd{63.7}{1.8} & 3.44 & \pmstd{40.2}{6.7} \\
\quad without the forward check & 1.58 & \pmstd{75.5}{3.8} & 2.13 & \pmstd{54.5}{4.3} & 3.33 & \pmstd{\best{47.7}}{4.6} \\
 
\bottomrule
\end{tabular}
\end{table}

\paragraph{Pretrained H-JEPA (three levels)} We next evaluate \cref{sec:s-multi} on H-JEPA~\citep{zhang2026hjepa}, a pretrained three-level hierarchy where one top-level step spans 20 environment steps, fitting one backward predictor to frozen top-level latents while leaving all original weights unchanged (\cref{tab:hjepa}). Because the official planner already solves 95.3\% of standard Four-Room tasks, we close the door between adjacent start and goal rooms so that the agent must cross three doors, where backward subgoals lift success from 58.2\% to 75.8\% (+17.6 points) whereas extra forward samples yield 57.3\%. In visual AntMaze~\citep{park2025ogbench}, standard three-cell goals lie within top-level forward reach, where backward subgoals with the pre-committed check match the stronger forward baseline (63.7\% versus 63.8\%). For five-cell goals fixed before evaluating any reported models (\cref{app:planner}), backward subgoals raise success from 21.3\% (21.8\% with more samples) to 40.2\% with the check (+18.4 points) and 47.7\% without the check (+25.9 points) using fewer total predictions per episode than the wider forward baseline. Removing the check creates a distance trade-off in AntMaze (54.5\% at three cells versus 47.7\% at five cells), so we report both rows alongside our pre-committed default. Paired exact McNemar tests confirm the five-cell gain across runs ($p < 0.005$, \cref{app:hier}).

\begin{table}[tb]
\begin{minipage}[t]{0.485\textwidth}
\centering
\caption{\textbf{Two-level hierarchical \nameshort{} in the nine-room maze.} Success rate (\%) by room distance with at most 49\,600 predictions per search.}
\label{tab:twolevel}
\footnotesize
\setlength{\tabcolsep}{4pt}
\vlinetabs
\begin{adjustbox}{max width=\linewidth}
\begin{tabular}{@{\hspace{3pt}}l ccc}
\toprule
Planner & Two rooms & Three rooms & Four or more \\
\midrule
\multicolumn{4}{@{\hspace{3pt}}l}{\emph{One level}} \\
Forward planning & \pmstd{72.5}{3.5} & \pmstd{33.2}{3.0} & \pmstd{7.3}{2.5} \\
Backward subgoals & \pmstd{94.5}{0.9} & \pmstd{74.7}{8.1} & \pmstd{18.2}{6.5} \\
\midrule
\multicolumn{4}{@{\hspace{3pt}}l}{\emph{Two levels}} \\
Forward planning & \pmstd{78.8}{1.5} & \pmstd{44.5}{1.3} & \pmstd{9.0}{2.6} \\
Backward at the lower level & \pmstd{91.2}{2.8} & \pmstd{54.2}{7.3} & \pmstd{19.8}{4.3} \\
Backward at the upper level & \pmstd{93.8}{0.3} & \pmstd{88.7}{2.0} & \pmstd{40.5}{4.1} \\
\rowcolor{black!10}Backward at both levels & \best{\pmstd{98.2}{0.6}} & \best{\pmstd{94.3}{0.8}} & \best{\pmstd{51.5}{3.9}} \\
 
\bottomrule
\end{tabular}
\end{adjustbox}
\end{minipage}\hfill
\begin{minipage}[t]{0.485\textwidth}
\centering
\caption{\textbf{Planner ablations.} Distant-goal success rate (\%) for \name{}. \cref{tab:main} reports Cube.}
\label{tab:ablations}
\footnotesize
\setlength{\tabcolsep}{4pt}
\vlinetabs
\begin{adjustbox}{max width=\linewidth}
\begin{tabular}{@{\hspace{3pt}}l ccc}
\toprule
Variant & PushT & Two-Room & Reacher \\
\midrule
\rowcolor{black!10}\name & \pmstd{68.0}{1.3} & \pmstd{82.7}{1.5} & \pmstd{59.5}{5.3} \\
\quad with optimized backward sequences & \pmstd{65.8}{3.2} & \pmstd{79.2}{2.0} & \pmstd{57.2}{5.0} \\
\midrule
\quad without the forward check & \pmstd{68.5}{1.5} & \pmstd{82.2}{2.4} & \pmstd{60.2}{5.1} \\
\quad with threshold $\delta = 0.3$ & \pmstd{66.7}{2.4} & \pmstd{79.8}{1.2} & \pmstd{50.8}{8.4} \\
\quad with threshold $\delta = 1.0$ & \pmstd{67.2}{3.1} & \pmstd{82.2}{2.4} & \pmstd{61.5}{5.8} \\
\quad without commitment to the goal & \pmstd{65.2}{0.6} & \pmstd{82.5}{1.8} & \pmstd{53.8}{2.5} \\
\quad with $M = 64$ backward rollouts & \pmstd{62.5}{1.5} & \pmstd{74.0}{0.9} & \pmstd{55.2}{2.1} \\
\quad with $M = 128$ backward rollouts & \pmstd{64.5}{0.5} & \pmstd{76.5}{1.5} & \pmstd{56.0}{6.5} \\
\quad with $M = 256$ backward rollouts & \pmstd{65.8}{2.8} & \pmstd{80.3}{1.0} & \pmstd{58.8}{6.8} \\
\quad with $H_b = 3$ backward steps & \pmstd{65.2}{4.3} & \pmstd{76.5}{0.5} & \pmstd{57.7}{5.3} \\
\quad with $H_b = 8$ backward steps & \pmstd{65.0}{1.0} & \pmstd{83.3}{1.0} & \pmstd{59.8}{8.1} \\
 
\bottomrule
\end{tabular}
\end{adjustbox}
\end{minipage}
\end{table}

\paragraph{Two-level hierarchical \nameshort{}} Adding a coarse bidirectional predictor spanning four action blocks on top of our flat nine-room maze model overcomes single-scale horizon limits (\cref{tab:twolevel}). Across 200 fresh episodes per distance with pre-committed settings (\cref{app:twolevel}), planning backward at both levels solves 98.2\% at two rooms, 94.3\% at three rooms and 51.5\% at four or more rooms, compared with 9.0\% when both levels plan forward (+42.5 points, over fivefold) and 18.2\% for single-scale backward subgoals. Coarse backward subgoals at the upper level provide the largest gain (40.5\% at four or more rooms), while fine-grained backward subgoals at the lower level add further improvements at every distance. Because episodes finish sooner, planning backward at both levels requires the fewest total predictions per episode of any variant (\cref{tab:twolevelcost}).

\subsection{Ablations}
\label{sec:s-ablations}

\paragraph{Fixed versus optimized backward rollouts} Jointly optimizing backward action sequences alongside forward sequences inside the cross-entropy method roughly doubles prediction count yet lowers success across PushT, Two-Room and Reacher (\cref{tab:ablations}), confirming that fixed random backward rollouts are simpler, cheaper and stronger.

\paragraph{Planner hyperparameters and forward check} Increasing backward rollouts $M$ from 64 to 512 steadily improves accuracy as subgoals cover a wider region around the goal. Three backward steps underperform the default five, whereas eight bring no consistent gain. Committing directly to a goal within half a step helps notably in PushT (68.0\% versus 65.2\%) and Reacher (59.5\% versus 53.8\%) while leaving Two-Room unchanged. On deterministic LeWorldModel tasks, the forward check has little impact at $\delta = 0.6$, whereas a strict $\delta = 0.3$ discards valid subgoals and lowers Reacher to 50.8\%. Given its clear benefit under random sideways drift and nearer AntMaze goals versus its slight cost on five-cell AntMaze, we treat the check as an optional safeguard (\cref{app:check}).

\paragraph{Representational effect of the backward loss} In short training runs on Two-Room and the nine-room maze, adding $\Lb$ improves forward-only planning and raises Spearman rank correlation between latent distance and shortest-path distance, though the forward-planning advantage fades under longer training (\cref{app:forward}). On full ten-epoch Two-Room training, predicting two steps forward instead of one step back achieves 52.3\% under the official planner, matching \name{} (51.8\%) and exceeding LeWorldModel (37.3\%). Any second prediction objective thus appears to explain most of the forward-only representation gain, whereas only backward prediction provides the subgoals that lift \name{} to 82.7\%.

\section{Related work}
\label{sec:related}

\paragraph{Long-horizon planning with latent world models} Recent approaches either retrieve subgoals via graph search over stored dataset observations~\citep{eysenbach2019sorb,oved2026shorthopslongplans,sakib2026longhorizonplanninglatentworld,you2026latentworldmodelsplan,jin2026dontshootendpreplay} or introduce auxiliary modules such as learned subgoal generators~\citep{cheng2026sagesubgoalconditionedactiongeneration}, temporal distance predictors~\citep{moukheiber2026longcloselearnedtemporal}, realizable subgoal objectives~\citep{lee2026metrowmlonghorizonlatentplanning}, nearer targets for frozen models~\citep{liu2026aimshortreachfar} or multi-level hierarchies~\citep{zhang2026hwm,zhang2026hjepa}, where subgoal selection remains the central bottleneck~\citep{caselli2026mindgappromisespitfalls}. By contrast, we generate subgoals directly from backward rollouts of the dynamics predictor without stored observations or separate generators.

\paragraph{Backward dynamics models} Classical search algorithms expand frontiers from both start and goal simultaneously~\citep{kuffner2000rrtconnect,holte2017mm}, while backward reinforcement learning models synthesize trajectories into high-value states~\citep{goyal2019recall,edwards2018fbrl,lai2020bmpo}. \citet{hoeftmann2023backward} distill shortest paths from random backward rollouts in a discrete world model into a policy, \citet{nair2018trass} reverse time in pixel space to guide planning and \citet{liu2025lbp} predict action-free latent subgoals recursively from the goal. In our method, action-conditioned backward rollouts come directly from a joint-embedding predictor and enter an unchanged forward planner. Forward-backward consistency similarly motivates filtering imagined steps~\citep{lyu2022cabi}, self-supervised training~\citep{yu2021playvirtual,yu2022ccwm} and rollout error estimation~\citep{scheinker2026roundtrip}.

\paragraph{Bidirectional training and auxiliary objectives} \citet{hegde2026lewam} include masked backward dynamics during training without backward planning, \citet{hu2026ibblwm} train a separate backward model solely for representation learning, \citet{huang2026bijepa} predicts bidirectionally without actions or planning and \citet{yalovetzky2026lehami} enforce reversible dynamics for forward stability while leaving backward planning to future work. Bidirectional prediction also appears in sequence modeling~\citep{nguyen2024bidirectional}, while representation learning often adds inverse dynamics~\citep{agrawal2016poking,pathak2017curiosity,deltajepa}, multi-step prediction~\citep{schwarzer2021spr,gloeckle2024mtp} or time-contrastive objectives~\citep{sermanet2018tcn}. Learned quasimetric distances~\citep{wang2023qrl,myers2024tmd} are orthogonal and could further complement our planning cost.

\section{Conclusion}
\label{sec:conclusion}

We introduced \name{}, a joint-embedding world model that predicts dynamics in both directions of time so that random backward rollouts from a given or generated goal provide intermediate subgoals for an unchanged forward planner. Across all four environments of LeWorldModel and nine-room mazes, backward subgoals consistently surpass compute-matched forward planners, retaining strong gains under irreversible one-way doors, stochastic noise, flow-matching generated goals and unseen layouts while combining cleanly with sparse memory. Extending the same principle to hierarchical planning expands the horizon with a two-level \nameshort{} model and transfers directly to pretrained flat and three-level hierarchical world models without retraining. More broadly, learning bidirectional dynamics offers a simple, general building block for long-horizon planning with joint-embedding world models.

\paragraph{Limitations and future directions} Backward subgoals help only beyond the forward horizon, while short single-scale rollouts cover a local neighbourhood around the goal and even a two-level hierarchy solves roughly half of four-room-or-more maze tasks without memory. Performance also degrades once goal-latent error reaches one step length (\cref{app:goals}), while all tested environments remain simulated, visually clean and mostly deterministic. Although backward subgoals stay ahead under Gaussian noise and sideways drift (\cref{app:noise}), deterministic backward prediction averages ambiguous predecessors whereas an initial conditional latent-variable model halved single-step error without consistent planning gains. Extending bidirectional world models to cluttered real-world scenes and destructive irreversible dynamics remains an important direction for future work.

\clearpage
\bibliographystyle{plainnat}
\bibliography{refs}

\clearpage
\appendix
\crefalias{section}{appendix}
\crefalias{subsection}{appendix}
\section{Training setup}
\label{app:setup}

\begin{table}[ht]
\centering
\caption{\textbf{Training hyperparameters.} LeWorldModel environments follow the original configuration, whereas the nine-room mazes and short-run analyses in \cref{app:forward} use a shorter schedule.}
\label{tab:hparams}
\footnotesize
\begin{tabular}{l l l}
\toprule
Setting & LeWorldModel environments & Maze and \cref{app:forward} \\
\midrule
Encoder & \multicolumn{2}{l}{ViT-Tiny, patch size 14, images of $224 \times 224$ pixels} \\
Latent dimension & \multicolumn{2}{l}{192} \\
Predictor & \multicolumn{2}{l}{transformer with 6 layers, 16 heads and adaptive layer normalization} \\
Action block & \multicolumn{2}{l}{5 environment steps} \\
History length & 3 frames & 1 frame \\
Optimizer & \multicolumn{2}{l}{AdamW, learning rate $5 \cdot 10^{-5}$} \\
Batch size & \multicolumn{2}{l}{128} \\
Training length & 10 epochs & 6000 steps \\
SIGReg weight $\lambda$ & \multicolumn{2}{l}{0.09 for forward training, 0.18 for training in both directions} \\
Weight of the backward loss & \multicolumn{2}{l}{1, equal to the weight of the forward loss} \\
\bottomrule
\end{tabular}
\end{table}

\paragraph{Nine-room maze} The maze comprises three by three rooms connected by doors in the interior walls, rendered in the visual style of Two-Room. The offline dataset contains 1.5 million frames collected via random exploration. During evaluation, we sample start and goal coordinates uniformly from free space while granting 30 action blocks for goals two rooms away, 40 blocks for three rooms and 60 blocks for four or more rooms.

\paragraph{Backward predictor for a frozen model} To fit a post-hoc backward predictor, we first encode the offline dataset once with the frozen encoder. We then initialize a separate copy of the predictor, action encoder and final projection, training it on $\Lb$ with the optimizer, batch size and ten-epoch schedule of LeWorldModel using a linear warm-up over the first 1\% of steps followed by cosine learning-rate decay.

\paragraph{Hierarchical world model} We train a three-level H-JEPA model in the Four-Room environment following the official implementation, hyperparameters and seven-epoch schedule~\citep{zhang2026hjepa}. Because of GPU memory limits, we split each batch of 128 sequences into two micro-batches during most of training with gradient accumulation, so that SIGReg is computed over 64 sequences per micro-batch. For visual AntMaze, we use the medium maze layout and official dataset of 25\,000 episodes rendered at $64 \times 64$ pixels, training for the original five epochs with the same two-way micro-batching while updating the learning-rate schedule once per full batch of 128 sequences. For backward planning, we initialize a separate copy of the top-level predictor from the forward top-level weights, add a learned direction embedding and train it on frozen top-level latents for 7000 steps with batch size 128, learning rate $3 \cdot 10^{-4}$, a 200-step linear warm-up and cosine decay. Both the forward top-level predictor and all lower levels remain completely frozen.

\section{Planner details}
\label{app:planner}

\begin{table}[ht]
\centering
\caption{\textbf{Planner configurations on LeWorldModel environments.} Predictions count single-latent predictor evaluations per planning step.}
\label{tab:planners}
\footnotesize
\setlength{\tabcolsep}{5pt}
\vlinetabs
\begin{tabular}{@{\hspace{3pt}}l ccccc}
\toprule
Planner & Sequences & Iterations & Horizon & Backward rollouts & Predictions \\
\midrule
Official planner & 300 & 30 & 5 & -- & 45\,000 \\
More samples & 635 & 30 & 5 & -- & 95\,250 \\
Longer horizon & 318 & 30 & 10 & -- & 95\,400 \\
Backward subgoals & 600 & 30 & 5 & 512 of 5 blocks & 95\,120 \\
\bottomrule
\end{tabular}
\end{table}

\paragraph{LeWorldModel environments} Every planner optimizes action sequences via the cross-entropy method with 30 elites (\cref{tab:planners}). For backward subgoals, we draw normalized backward actions independently from a standard normal distribution while setting the check threshold to $\delta = 0.6$ and the step penalty to $\alpha = 0.1$. The longer-horizon forward baseline minimizes $\min_{0 \le j \le 5} \bigl( \| \zhat{5+j} - \z{g} \|_2 / s + \alpha j \bigr)$, mirroring \cref{eq:cost} with additional forward steps in place of backward steps.

\paragraph{Nine-room maze} All maze planners run the improved cross-entropy method~\citep{pinneri2020icem} with 300 sequences, 30 elites, 10 iterations and a horizon of 16 blocks, replanning after every executed block. Because maze goals span longer distances, we compute subgoals once at episode start from 512 backward rollouts of 32 blocks using temporally persistent random actions that maintain their direction over several blocks. Among states passing the forward check, we retain 1024 representatives via farthest-point sampling, assigning each representative the smallest backward step count $D_k$ among the states assigned to it. The forward planner minimizes
\begin{equation}
\min_{1 \le t \le 16,\, k} \Bigl( \alpha (t + D_k) + \tfrac{1}{s} \bigl\| \zhat{t} - \tilde z_k \bigr\|_2 \Bigr) ,
\label{eq:mazecost}
\end{equation}
including the goal itself with $D_k = 0$, whereas forward-only baselines apply the same objective with the goal as the sole target. Computing and checking the backward rollouts adds 32\,768 predictions once per episode on top of 48\,000 predictions per planning step, so that doubling the forward sample count already exceeds our total prediction budget after the first planning step.

\paragraph{Hierarchical world model} The official planner of H-JEPA optimizes actions at each level via gradient descent for up to 90 iterations, using 200 samples with horizon six at the top level, 200 samples with horizon two at the middle level and 50 samples with horizon two at the bottom level. Our wider forward baseline raises top-level samples to 244. Backward subgoals come from 512 top-level backward rollouts of length five, drawing latent actions uniformly from empirical top-level actions in the training dataset while keeping $\delta = 0.6$ and $\alpha = 0.1$. Subgoals are recomputed whenever the top level replans. We compute the step scale $s$ as the 0.9 quantile of distances between the initial episode latent and 512 single-step forward predictions from it. Because H-JEPA minimizes squared latent distance, we likewise square the objective of \cref{eq:cost}. Prediction counts in \cref{tab:hjepa} include all backward rollouts, forward checks and scale estimates. For the harder Four-Room benchmark, we evaluate 200 episodes with a 350-step budget, sampling start and goal uniformly from adjacent rooms separated by a closed door.

In visual AntMaze, the official planner uses 400 samples with horizon five at the top level, 100 samples with horizon two at the middle level and 100 samples with horizon four at the bottom level, whereas the wider forward baseline uses 491 top-level samples while all backward subgoal parameters remain identical to Four-Room. Both distance splits comprise 200 episodes generated via the official code, allowing 350 environment steps at distance three (as in the original benchmark) and 550 steps at distance five (scaling proportionally with median expert path length). We selected distance five prior to evaluating any reported checkpoints using an independent pilot model, requiring that the official planner solve between 15\% and 55\% of episodes while placing the goal initially outside the backward rollout reach in over 80\% of tasks without inspecting backward-subgoal success rates. An initial candidate of six to eight cells failed the first criterion because the official planner solved zero of 32 pilot tasks, whereas testing distances four and five on separate pilot splits left only distance five satisfying both criteria.

Comparing paired episode outcomes via exact two-sided McNemar tests yields maximum $p$-values across training seeds of $4.2 \cdot 10^{-5}$ in Four-Room and $0.005$ in five-cell AntMaze against the wider forward baseline ($0.004$ and $0.014$ against the official planner), whereas no comparison reaches significance at distance three ($p > 0.06$).

\begin{table}[ht]
\centering
\caption{\textbf{Planning latency in seconds per search.} Measured on a single environment on a Quadro RTX 6000 GPU.}
\label{tab:latency}
\footnotesize
\setlength{\tabcolsep}{5pt}
\vlinetabs
\begin{tabular}{@{\hspace{3pt}}l cc cc}
\toprule
& \multicolumn{2}{c}{LeWorldModel} & \multicolumn{2}{c}{H-JEPA} \\
\cmidrule(lr){2-3}\cmidrule(lr){4-5}
Planner & Two-Room & PushT & Four rooms & AntMaze \\
\midrule
Official planner & 0.94 & 0.94 & \pmstd{5.35}{0.13} & \pmstd{6.75}{0.11} \\
More samples & 1.75 & 1.75 & \pmstd{5.46}{0.10} & \pmstd{6.56}{0.14} \\
Longer horizon & 2.02 & 2.02 & -- & -- \\
Backward subgoals & 1.77 & 1.77 & \pmstd{5.25}{0.07} & \pmstd{6.99}{0.42} \\
\bottomrule
\end{tabular}
\end{table}

\paragraph{Computation time} As reported in \cref{tab:latency}, we measure single-search wall-clock latency after GPU warm-up. For LeWorldModel, averages over 60 searches vary by roughly one millisecond, showing that backward subgoals match wider forward sampling within 1\% while running faster than longer-horizon forward search because backward rollouts require only five batched steps. For H-JEPA, we time full three-level replanning calls over three repetitions. Because gradient descent terminates upon convergence, one full search uses on average roughly 49\,000, 56\,000 and 50\,000 predictions for the official, wider forward and backward-subgoal planners in Four-Room (and 70\,000, 83\,000 and 77\,000 in AntMaze), resulting in closely matched wall-clock latencies since sequential iterations dominate GPU batch size.

\section{Planning with different numbers of predictions}
\label{app:scaling}

\begin{figure}[ht]
\centering
\includegraphics[width=0.55\textwidth]{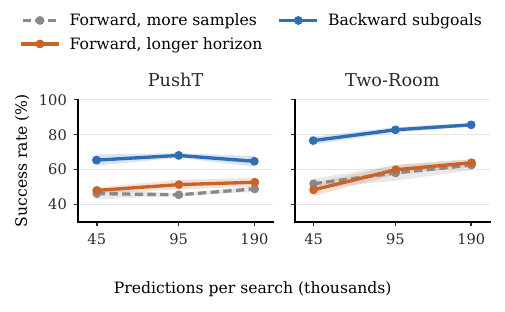}
\caption{\textbf{Compute scaling.} Distant-goal success rate of \nameshort{} models as predictions per planning step vary, with shaded standard deviations.}
\label{fig:scaling}
\end{figure}

To verify that our comparison in \cref{tab:main} does not depend on the specific prediction budget of roughly 95\,000 calls per search, we re-evaluate PushT and Two-Room at approximately half and twice that budget by scaling only the number of forward sequences. Specifically, we test 300, 635 and 1270 sequences for wider forward sampling, 150, 318 and 636 for longer-horizon forward search and 265, 600 and 1232 for backward subgoals while keeping 512 backward rollouts fixed.

As shown in \cref{fig:scaling}, backward subgoals achieve the highest success rate across every tested budget. In Two-Room, even backward subgoals at roughly 45\,000 predictions (76.5\%) surpass both forward planners allocated roughly 190\,000 predictions (62.5\% and 63.8\%). In PushT, all three planners change little with extra samples, including a minor fluctuation for backward subgoals between 95\,000 and 190\,000 predictions within one standard deviation. Consequently, scaling forward compute alone does not close the performance gap in either environment.

\section{Tree search for subgoals in the maze}
\label{app:tree}

\begin{table}[ht]
\centering
\caption{\textbf{Maze tree search.} Success rate (\%) by room distance when all planners within a block share the same start-of-episode prediction budget.}
\label{tab:tree}
\footnotesize
\setlength{\tabcolsep}{5pt}
\vlinetabs
\begin{tabular}{@{\hspace{3pt}}l ccc}
\toprule
Planner & Two rooms & Three rooms & Four or more \\
\midrule
\multicolumn{4}{@{\hspace{3pt}}l}{\textit{40\,960 predictions}} \\
Forward planning & \pmstd{57.0}{4.4} & \pmstd{25.0}{4.6} & \pmstd{5.0}{2.6} \\
\rowcolor{black!10}Backward subgoals & \pmstd{94.0}{2.6} & \pmstd{58.3}{1.2} & \pmstd{12.7}{4.0} \\
\quad with learned backward actions & \pmstd{81.0}{2.0} & \pmstd{45.3}{2.5} & \pmstd{10.7}{2.5} \\
Tree search & \best{\pmstd{97.3}{1.5}} & \best{\pmstd{69.3}{1.5}} & \best{\pmstd{15.0}{6.6}} \\
\midrule
\multicolumn{4}{@{\hspace{3pt}}l}{\textit{61\,440 predictions}} \\
Forward planning & \pmstd{57.7}{2.1} & \pmstd{21.0}{4.6} & \pmstd{5.0}{2.0} \\
\rowcolor{black!10}Backward subgoals & \pmstd{95.3}{3.2} & \pmstd{61.7}{3.1} & \pmstd{13.3}{4.9} \\
\quad with learned backward actions & \pmstd{84.7}{4.9} & \pmstd{44.7}{2.1} & \best{\pmstd{13.7}{6.5}} \\
Tree search with forward check & \best{\pmstd{96.7}{2.3}} & \best{\pmstd{69.3}{1.2}} & \pmstd{13.0}{2.0} \\
 
\bottomrule
\end{tabular}
\end{table}

Because random backward rollouts seldom traverse more than two or three rooms, we test whether directed bidirectional search discovers stronger subgoals in the nine-room maze (\cref{tab:tree}). Every planner within a budget block uses the same trained models and replans with \cref{eq:mazecost}, differing solely in how start-of-episode predictions are spent. Random backward subgoals use 640 or 960 rollouts of 32 blocks (counting the forward check), whereas forward planning spends the exact same budget on extra sequences during the first planning step.

Our tree search follows RRT-Connect~\citep{kuffner2000rrtconnect} by expanding a forward tree from the start latent alongside a backward tree from the goal latent. Across 40 rounds, we expand 32 nodes per tree with 16 candidate actions each. For half of the expanded nodes, we keep the transition ending closest to a randomly sampled node in the opposite tree, whereas for the other half we keep the transition ending farthest from all nodes already in the same tree. A candidate state enters its tree only when its distance to every existing node in that tree exceeds $0.25 s$. All backward-tree nodes act as subgoals, while if the two trees approach within $0.5 s$ of each other, every node along the connecting path from the start also becomes a subgoal with $D_k$ counting remaining path blocks to the goal. When applying the forward check, we retain a backward-tree transition only if one forward step returns within $\delta = 0.6$ of its parent node.

While forward expansions sample standard normal actions, backward expansions sample actions from a lightweight mixture-density network outputting eight Gaussian components trained for 4000 steps on frozen latents to predict valid incoming actions. To separate the effect of this action prior from tree expansion itself, we additionally evaluate random backward rollouts drawing actions from the same network.

As reported in \cref{tab:tree}, bidirectional tree search raises three-room success from 58.3\% (random backward rollouts) to 69.3\%, compared with 25.0\% for compute-matched forward planning. Replacing temporally persistent random actions with the learned action prior lowers the success rate of random backward rollouts (45.3\%), likely because the prior samples each step independently instead of persisting along corridors, confirming that the tree search itself drives the gain. Goals four or more rooms away remain difficult for all single-scale planners (10.7\% to 15.0\%). We retain simple random backward rollouts as our default method because they capture most of the improvement over forward planning without requiring an auxiliary action-prior network.

\section{Two-level hierarchical \nameshort{}}
\label{app:twolevel}

\begin{table}[ht]
\centering
\caption{\textbf{Prediction counts for two-level hierarchical \nameshort{}.} Per-search budget, episode-start budget and mean total predictions per episode (millions) corresponding to \cref{tab:twolevel}.}
\label{tab:twolevelcost}
\footnotesize
\setlength{\tabcolsep}{5pt}
\vlinetabs
\begin{tabular}{@{\hspace{3pt}}l cc ccc}
\toprule
& & & \multicolumn{3}{c}{Millions per episode} \\
\cmidrule(lr){4-6}
Planner & Per search & Once per episode & Two & Three & Four or more \\
\midrule
Forward planning (one level) & 49\,600 & 0 & 0.81 & 1.71 & 2.91 \\
Backward subgoals (one level) & 49\,600 & 32\,768 & 0.54 & 1.12 & 2.75 \\
\midrule
Forward planning (two levels) & 49\,600 & 0 & 0.71 & 1.55 & 2.88 \\
Backward at the lower level & 48\,512 & 0 & 0.54 & 1.37 & 2.68 \\
Backward at the upper level & 48\,000 & 24\,576 & 0.47 & 0.87 & 2.28 \\
\rowcolor{black!10}Backward at both levels & 48\,512 & 24\,576 & 0.45 & 0.78 & 2.10 \\
 
\bottomrule
\end{tabular}
\end{table}

\paragraph{Coarse predictor} We construct a coarse bidirectional predictor matching the architecture and initial weights of \nameshort{}, replacing only the action encoder so that it accepts the concatenated actions of $k = 4$ consecutive blocks. As in \cref{eq:lb}, a learned direction embedding indicates forward prediction four blocks ahead or backward prediction four blocks earlier. We train this coarse predictor for 6000 steps on frozen encoder latents with batch size 256 and learning rate $5 \cdot 10^{-5}$, leaving the encoder and fine-grained predictor unchanged.

\paragraph{Upper and lower planning levels} At episode start, we run 512 coarse backward rollouts of 24 steps from the goal (spanning 96 action blocks) with forward-check threshold $\delta = 1$ to account for larger coarse prediction errors. Prior to every executed action block, the upper level optimizes 300 sequences of eight coarse steps over 10 improved cross-entropy iterations under \cref{eq:mazecost} (weighting each coarse step as four blocks), passing the predicted state after one coarse step as the target for the lower level. The lower level then optimizes 300 fine-grained sequences of eight blocks over 10 iterations using 32 backward rollouts of eight blocks initialized from that upper-level target, switching directly to the true goal once any fine rollout ends within $0.5 s$ of it. In ablations disabling backward subgoals at either level, that level minimizes direct distance to its assigned target.

\paragraph{Evaluation protocol} We tuned hyperparameters on separate pilot episodes with one model before freezing all settings and evaluation rows of \cref{tab:twolevel}. The final evaluation uses the trained models from \cref{tab:maze} on 200 fresh episodes per distance with step penalty $\alpha = 0.05$ across all planners (compared with $\alpha = 0.1$ in \cref{tab:maze}, accounting for higher single-scale baselines). Even tuning single-scale backward subgoals to its own best pilot penalty ($\alpha = 0.0125$) yields only $19.2 \pm 8.9$\% on four or more rooms compared with $18.2 \pm 6.5$\% in \cref{tab:twolevel}. As shown in \cref{tab:twolevelcost}, planning backward at both levels uses the fewest total predictions per episode at every distance because episodes terminate much sooner.

\section{Subgoals from stored observations}
\label{app:graph}

\begin{table}[ht]
\centering
\caption{\textbf{Subgoals from stored observations in seen environments.} Success rate (\%) by number of stored trajectories (17 frames in the maze, 16 in Two-Room).}
\label{tab:graph}
\footnotesize
\setlength{\tabcolsep}{5pt}
\vlinetabs
\begin{tabular}{@{\hspace{3pt}}l c ccc c}
\toprule
& & \multicolumn{3}{c}{Maze} & \\
\cmidrule(lr){3-5}
Planner & Sequences & Two rooms & Three rooms & Four or more & Two-Room \\
\midrule
Forward planning with more samples & 0 & \pmstd{64.3}{2.1} & \pmstd{29.0}{4.4} & \pmstd{6.3}{2.9} & \pmstd{59.0}{5.1} \\
\rowcolor{black!10}Backward subgoals & 0 & \pmstd{94.7}{2.1} & \pmstd{59.0}{1.7} & \pmstd{10.7}{4.2} & \pmstd{82.7}{2.1} \\
\midrule
Graph of stored observations & 16 & \pmstd{93.3}{2.3} & \pmstd{81.0}{2.6} & \pmstd{26.7}{9.7} & \pmstd{89.2}{7.1} \\
 & 64 & \pmstd{98.0}{1.0} & \pmstd{97.3}{1.5} & \pmstd{43.7}{2.5} & \pmstd{98.0}{0.5} \\
 & 256 & \best{\pmstd{98.3}{1.2}} & \best{\pmstd{99.3}{0.6}} & \best{\pmstd{51.7}{4.7}} & \best{\pmstd{98.5}{0.5}} \\
 
\bottomrule
\end{tabular}
\end{table}

Several prior methods retrieve subgoals from graphs built over stored observations~\citep{eysenbach2019sorb,oved2026shorthopslongplans}, whereas our planner imagines subgoals solely from the world model and the goal. To quantify the value of stored same-environment trajectories, we compare against a latent observation-graph planner using the exact same forward search budget.

We construct the graph by encoding randomly sampled training trajectories as nodes, placing unit-cost edges between consecutive frames plus shortcut edges of cost $d(z_u, z_v)$ whenever $d(z_u, z_v) < \tau$. Shortest-path distances to the goal on this graph then replace backward step counts inside \cref{eq:cost}. Because performance depends strongly on $\tau$, we sweep five thresholds in $[0.35, 1.5]$ for the maze and four in $[0.5, 1.5]$ for Two-Room, reporting the test-best threshold per row in \cref{tab:graph} to give the graph baseline a generous comparison.

In the seen training environments (\cref{tab:graph}), stored sequences strongly outperform buffer-free backward subgoals at three or more rooms because recorded trajectories span the full map, solving nearly all Two-Room and three-room tasks with 64 sequences. Nevertheless, the graph baseline degrades sharply when mistuned, dropping below backward subgoals at all maze distances once $\tau \ge 1$. Stored trajectories thus provide strong subgoals when abundant observations of the deployment layout exist, whereas backward subgoals provide strong gains without memory.

\subsection{Unseen mazes}
\label{app:unseen}

\begin{table}[ht]
\centering
\caption{\textbf{Unseen nine-room mazes.} Success rate (\%) comparing stored-observation graphs, backward subgoals and their combination by sequence source and count.}
\label{tab:unseen}
\footnotesize
\setlength{\tabcolsep}{4pt}
\vlinetabs
\begin{adjustbox}{max width=\textwidth}
\begin{tabular}{@{\hspace{3pt}}l c ccc ccc}
\toprule
& & \multicolumn{3}{c}{Without backward subgoals} & \multicolumn{3}{c}{With backward subgoals} \\
\cmidrule(lr){3-5}\cmidrule(lr){6-8}
Source & Sequences & Two rooms & Three rooms & Four or more & Two rooms & Three rooms & Four or more \\
\midrule
\rowcolor{black!10}None & 0 & \pmstd{49.7}{1.6} & \pmstd{11.8}{4.7} & \pmstd{3.8}{1.6} & \pmstd{78.5}{2.6} & \pmstd{30.2}{2.8} & \pmstd{5.9}{1.6} \\
\midrule
Other mazes & 16 & \pmstd{63.9}{1.2} & \pmstd{22.9}{6.5} & \pmstd{5.2}{2.8} & \pmstd{74.0}{2.1} & \pmstd{29.9}{6.0} & \pmstd{4.5}{2.2} \\
 & 64 & \pmstd{72.9}{1.0} & \pmstd{34.4}{1.0} & \pmstd{7.3}{1.8} & \pmstd{77.4}{3.0} & \pmstd{32.6}{0.6} & \pmstd{5.2}{1.0} \\
 & 256 & \pmstd{79.2}{2.1} & \pmstd{32.6}{1.6} & \pmstd{3.8}{0.6} & \pmstd{77.8}{1.2} & \pmstd{32.3}{2.1} & \pmstd{3.1}{1.0} \\
\midrule
Test maze & 4 & \pmstd{53.1}{2.1} & \pmstd{23.6}{4.2} & \pmstd{6.3}{2.8} & \pmstd{77.4}{1.6} & \pmstd{30.2}{0.0} & \pmstd{5.2}{3.6} \\
 & 16 & \pmstd{84.7}{2.4} & \pmstd{55.6}{1.6} & \pmstd{16.7}{1.0} & \pmstd{87.8}{1.6} & \pmstd{53.8}{2.4} & \pmstd{11.8}{1.6} \\
 & 64 & \pmstd{92.7}{1.0} & \pmstd{70.8}{4.5} & \pmstd{33.7}{1.6} & \pmstd{92.4}{2.2} & \pmstd{70.1}{4.2} & \pmstd{32.6}{5.1} \\
 & 256 & \pmstd{96.5}{2.2} & \pmstd{82.3}{4.5} & \pmstd{43.1}{2.6} & \pmstd{99.0}{1.0} & \pmstd{81.3}{3.8} & \pmstd{43.1}{5.1} \\
 
\bottomrule
\end{tabular}
\end{adjustbox}
\end{table}

We next evaluate generalization to unseen maze layouts by generating 192 loop-free three-by-three room topologies and holding out 24 layouts strictly for testing. Training follows the single-maze setup for 36\,000 steps while grouping every batch into four distinct layouts with SIGReg applied per layout as well as across the full batch so that the encoder preserves agent position across layouts. We evaluate 96 test episodes per distance, supplying the graph planner with trajectories either from training layouts or from the test layout itself while reporting the better of $\tau \in \{0.5, 0.75\}$ per row in \cref{tab:unseen}.

To combine both subgoal sources, we query the observation graph whenever a graph node connected to the goal lies within $\tau s$ of the start latent at episode start, falling back to backward subgoals otherwise. We adopted this fallback rule after directly merging imagined and stored nodes into one graph degraded performance on dense test-maze graphs, likely because imagined states near walls created false shortcut edges across walls.

As reported in \cref{tab:unseen}, buffer-free backward subgoals lift unseen-maze success from 49.7\% to 78.5\% at two rooms and from 11.8\% to 30.2\% at three rooms. Graphs built from 64 to 256 trajectories of other training mazes roughly match but never clearly surpass buffer-free backward subgoals because stored corridors cross doorways absent in the test layout. Only graphs containing at least 16 trajectories from the test maze itself clearly outperform backward subgoals. Across nearly every row, the combined planner matches the stronger of its two components, boosting sparse four-sequence test-maze graphs from 53.1\% to 77.4\% at two rooms while matching dense 64- and 256-sequence graphs once experience accumulates.

\section{Backward subgoals in stochastic environments}
\label{app:noise}

\begin{table}[ht]
\centering
\caption{\textbf{Stochastic nine-room mazes.} Success rate (\%) of models trained and evaluated under Gaussian action noise or unobservable sideways drift.}
\label{tab:noise}
\footnotesize
\setlength{\tabcolsep}{5pt}
\vlinetabs
\begin{tabular}{@{\hspace{3pt}}l ccc ccc}
\toprule
& \multicolumn{3}{c}{Forward planning} & \multicolumn{3}{c}{Backward subgoals} \\
\cmidrule(lr){2-4}\cmidrule(lr){5-7}
Dynamics & Two & Three & Four or more & Two & Three & Four or more \\
\midrule
No noise & \pmstd{56.3}{6.7} & \pmstd{20.0}{4.4} & \pmstd{7.3}{1.5} & \best{\pmstd{94.7}{2.1}} & \best{\pmstd{58.0}{0.0}} & \best{\pmstd{10.3}{3.8}} \\
Gaussian noise, $\sigma = 0.5$ & \pmstd{70.3}{1.5} & \pmstd{46.3}{9.6} & \pmstd{18.0}{4.6} & \best{\pmstd{94.0}{3.0}} & \best{\pmstd{88.7}{1.5}} & \best{\pmstd{33.7}{4.5}} \\
Gaussian noise, $\sigma = 1.0$ & \pmstd{79.0}{2.0} & \pmstd{57.3}{6.5} & \pmstd{28.3}{13.6} & \best{\pmstd{98.0}{1.0}} & \best{\pmstd{96.3}{0.6}} & \best{\pmstd{59.7}{11.2}} \\
Random sideways motion & \pmstd{57.3}{4.9} & \pmstd{23.7}{5.0} & \pmstd{9.0}{2.6} & \best{\pmstd{67.0}{1.0}} & \best{\pmstd{45.7}{2.3}} & \best{\pmstd{11.3}{3.5}} \\
 
\bottomrule
\end{tabular}
\end{table}

In stochastic environments, distinct preceding states can transition into the same next state, causing a deterministic backward predictor to predict their average. We test this effect in two stochastic variants of the nine-room maze on 100 episodes per distance (\cref{tab:noise}, re-evaluating the deterministic baseline on the same episodes). In the first variant, zero-mean Gaussian noise of standard deviation $\sigma$ perturbs every executed action in $[-1, 1]^2$. In the second variant, the agent additionally drifts sideways by a distance equal to its action norm towards a random side chosen independently per block and hidden from the model.

Under Gaussian noise, backward subgoals remain strongly superior at every distance, while both planners solve more distant tasks than in the deterministic maze. Under unobservable sideways drift, backward subgoals retain margins of 9.7 percentage points at two rooms (67.0\% versus 57.3\%) and 22.0 percentage points at three rooms (45.7\% versus 23.7\%), although no clear margin remains at four or more rooms. We also tested a conditional variational autoencoder backward predictor with a latent variable selecting among predecessors. Although the best of eight latent samples halved single-step backward error under Gaussian noise, it did not consistently improve planning success in either stochastic maze, so we retain the simpler deterministic predictor.

\section{Backward subgoals in a maze with one-way doors}
\label{app:oneway}

\begin{table}[ht]
\centering
\caption{\textbf{Prediction counts in the one-way-door maze.} Mean predictions per episode (millions) corresponding to \cref{tab:oneway}.}
\label{tab:onewaycost}
\footnotesize
\setlength{\tabcolsep}{5pt}
\vlinetabs
\begin{tabular}{@{\hspace{3pt}}l ccc}
\toprule
Planner & Two rooms & Three rooms & Four or more \\
\midrule
Forward planning & 1.08 & 1.86 & 2.73 \\
\quad with twice as many samples & 2.01 & 3.71 & 5.44 \\
\rowcolor{black!10}Backward subgoals & 0.55 & 1.35 & 2.62 \\
\quad without the forward check & 0.59 & 1.41 & 2.63 \\
\midrule
\multicolumn{4}{@{\hspace{3pt}}l}{\emph{Forward predictor with negated actions}} \\
Backward subgoals & 0.74 & 1.72 & 2.76 \\
\quad without the forward check & 0.70 & 1.69 & 2.71 \\
 
\bottomrule
\end{tabular}
\end{table}

\paragraph{Environment} The eight outer rooms form a directed ring in which every doorway permits traversal in only one direction, while two bidirectional doorways link the central room to the upper-middle and lower-middle rooms. Moving against a one-way door stops the agent identically to a wall, while the rendered observations give no visual cue of door directionality so that dynamics must be learned solely from transitions. We train new models under the standard single-maze budget, define room distances along directed legal paths and evaluate 100 episodes per distance. As shown in \cref{tab:onewaycost}, backward subgoals use fewer total predictions per episode than forward planning at every distance.

\paragraph{Reversal with the forward predictor} If transitions were symmetric, negating actions inside the forward predictor would suffice without learning backward dynamics. As reported in \cref{tab:oneway}, negated-action forward rollouts still exceed plain forward search at two and three rooms yet lag substantially behind the learned backward predictor (27.3\% versus 57.3\% at three rooms). Applying the forward consistency check does not close this gap, retaining 36\% to 40\% of negated-action rollouts versus 55\% to 58\% of learned backward rollouts.

\paragraph{Probing transitions at doorways} Directly probing predictions adjacent to one-way doors reveals 100\% accuracy along permitted directions. Against the permitted direction, the forward predictor erroneously crosses the door in $24.2 \pm 4.3$\% of probes, whereas the backward predictor imagines an illegal predecessor across the door in $46.5 \pm 6.2$\% of probes. Because both predictors share this mistake, filtering via the forward check retains $98.8 \pm 1.6$\% of those invalid backward transitions, slightly raising the share of illegal doorway crossings among inter-room transitions in backward rollouts from $25.8 \pm 6.2$\% to $30.6 \pm 5.7$\%. Nevertheless, roughly 70\% of imagined inter-room crossings respect the directed doors, which suffices for the large planning advantage in \cref{tab:oneway}.

\section{Inaccurate and generated goals}
\label{app:goals}

\begin{table}[ht]
\centering
\caption{\textbf{Perturbed goal latents.} Distant-goal success rate (\%) when adding a fixed random vector of length $\eta s$ to the goal latent.}
\label{tab:noisygoal}
\footnotesize
\setlength{\tabcolsep}{4pt}
\vlinetabs
\begin{adjustbox}{max width=\textwidth}
\begin{tabular}{@{\hspace{3pt}}l ccc ccc}
\toprule
& \multicolumn{3}{c}{Two-Room} & \multicolumn{3}{c}{PushT} \\
\cmidrule(lr){2-4}\cmidrule(lr){5-7}
Perturbation & More samples & Longer horizon & Backward subgoals & More samples & Longer horizon & Backward subgoals \\
\midrule
No perturbation & \pmstd{59.0}{5.1} & \pmstd{59.2}{1.0} & \best{\pmstd{82.7}{2.1}} & \pmstd{48.5}{0.9} & \pmstd{51.8}{3.4} & \best{\pmstd{66.2}{2.3}} \\
$\eta = 0.25$ & \pmstd{57.3}{4.6} & \pmstd{58.5}{2.5} & \best{\pmstd{82.2}{2.8}} & \pmstd{45.7}{1.0} & \pmstd{50.8}{1.0} & \best{\pmstd{66.2}{1.0}} \\
$\eta = 0.5$ & \pmstd{57.2}{1.4} & \pmstd{57.2}{1.5} & \best{\pmstd{77.5}{2.2}} & \pmstd{45.7}{1.8} & \pmstd{47.8}{1.8} & \best{\pmstd{53.2}{3.2}} \\
$\eta = 1.0$ & \best{\pmstd{53.5}{2.3}} & \pmstd{51.5}{2.3} & \pmstd{53.0}{2.8} & \best{\pmstd{46.7}{1.4}} & \pmstd{45.2}{2.3} & \pmstd{45.7}{2.1} \\
 
\bottomrule
\end{tabular}
\end{adjustbox}
\end{table}

Because backward rollouts originate at the goal latent, goal estimation errors could propagate to all subgoals. To quantify this sensitivity, we perturb the encoded goal latent by a fixed random vector of norm $\eta s$ per episode while measuring simulator success against the true unperturbed goal (\cref{tab:noisygoal}, re-evaluated with \nameshort{} models at the distances of \cref{tab:main}). At $\eta = 0.25$, backward subgoals lose almost no accuracy. At $\eta = 0.5$, they still lead the stronger forward baseline by roughly 20 points in Two-Room and five points in PushT. Once $\eta = 1.0$, corresponding to one large step in latent space, all planners converge to comparable accuracy so that the advantage disappears.

\begin{table}[ht]
\centering
\caption{\textbf{Conditional flow-matching generated goals.} Distant-goal success rate (\%) using observed or generated goal images.}
\label{tab:imagined}
\footnotesize
\setlength{\tabcolsep}{5pt}
\vlinetabs
\begin{tabular}{@{\hspace{3pt}}ll ccc}
\toprule
Environment & Goal image & More samples & Longer horizon & Backward subgoals \\
\midrule
Two-Room & True goal & \pmstd{59.0}{5.1} & \pmstd{59.2}{1.0} & \best{\pmstd{82.7}{2.1}} \\
 & Generated goal & \pmstd{55.7}{3.0} & \pmstd{57.8}{2.8} & \best{\pmstd{82.0}{2.2}} \\
\midrule
PushT, block only & True goal & \pmstd{60.0}{2.2} & \pmstd{61.3}{2.8} & \best{\pmstd{81.3}{2.5}} \\
 & Generated goal & \pmstd{57.0}{1.8} & \pmstd{55.8}{2.9} & \best{\pmstd{78.3}{3.3}} \\
 
\bottomrule
\end{tabular}
\end{table}

\begin{figure}[ht]
\centering
\includegraphics[width=\textwidth]{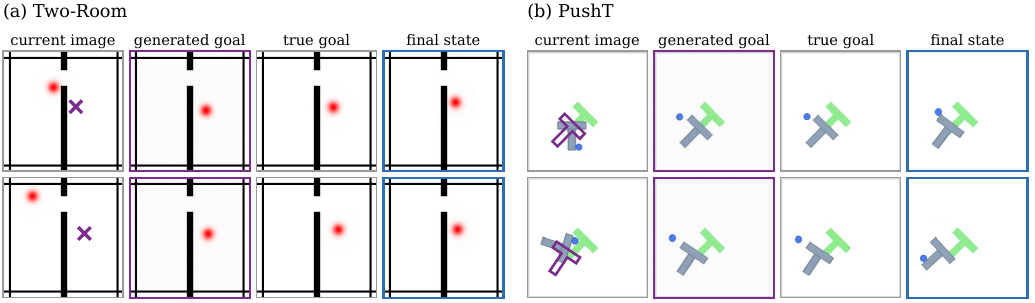}
\caption{\textbf{Generated-goal planning episodes.} Violet markers indicate the task description (target position in Two-Room, target block pose in PushT), while the final frames come from backward subgoals on randomly sampled episodes.}
\label{fig:imagined}
\end{figure}

We further test synthetic goals produced by conditional flow-matching models~\citep{lipman2023flow} trained on held-out trajectories to generate a goal image from the starting image and a task specification. In Two-Room, the specification gives target coordinates quantized to a 16-pixel grid. In PushT, it gives the target block position and angle while leaving agent placement free, so we evaluate block alignment for both observed and generated goals. All planners receive the identical generated image while success is evaluated in the simulator against the true target.

As reported in \cref{tab:imagined}, generated goals lower backward-subgoal success by at most three percentage points relative to true goal images, maintaining margins exceeding 20 percentage points over the stronger forward baseline in both environments. Visually (\cref{fig:imagined}), generated Two-Room goals place the agent on average 7.7 pixels from the true target (versus a 16-pixel success tolerance), while in PushT the agent marker is absent or occluded in roughly 5\% of generations. Although both environments are visually clean, these results confirm that backward subgoals work effectively from generated task descriptions without photographed goal frames.

\section{Hierarchical world model in AntMaze}
\label{app:hier}

\begin{figure}[ht]
\centering
\includegraphics[width=\linewidth]{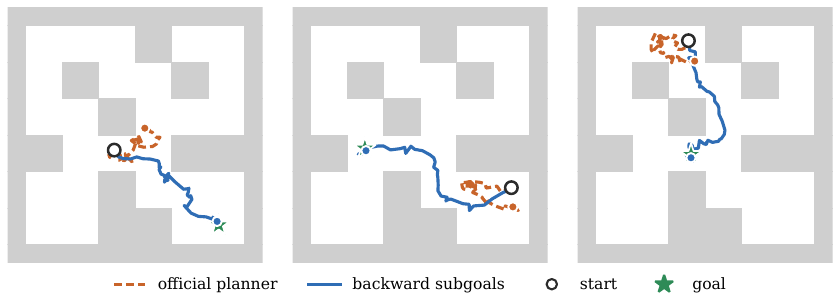}
\caption{\textbf{Visual AntMaze trajectories at distance five.} Three episodes solved by backward subgoals across all runs and solved by the official planner in none.}
\label{fig:antmaze}
\end{figure}

\cref{fig:antmaze} illustrates representative five-cell AntMaze episodes where backward subgoals succeed while the official forward planner fails to navigate around maze walls. Computing paired success-rate gains of backward subgoals over the wider forward baseline across the three training seeds yields mean improvements of $18.5 \pm 4.8$ percentage points in Four-Room and $18.3 \pm 5.5$ percentage points at five cells in AntMaze, with exact paired McNemar tests confirming statistical significance across all runs ($p < 0.005$).

\section{Forward check}
\label{app:check}

\begin{table}[ht]
\centering
\caption{\textbf{Ablation of the forward consistency check in the nine-room maze.} Success rate (\%) by room distance with and without checking backward rollouts.}
\label{tab:check}
\footnotesize
\setlength{\tabcolsep}{5pt}
\vlinetabs
\begin{tabular}{@{\hspace{3pt}}l ccc ccc}
\toprule
& \multicolumn{3}{c}{Without the check} & \multicolumn{3}{c}{With the check} \\
\cmidrule(lr){2-4}\cmidrule(lr){5-7}
Dynamics & Two & Three & Four or more & Two & Three & Four or more \\
\midrule
No noise & \pmstd{93.7}{1.5} & \pmstd{52.0}{3.0} & \best{\pmstd{11.3}{4.6}} & \best{\pmstd{95.0}{3.5}} & \best{\pmstd{54.0}{3.0}} & \pmstd{10.7}{2.5} \\
Gaussian noise, $\sigma = 1.0$ & \best{\pmstd{98.7}{0.6}} & \best{\pmstd{95.3}{1.5}} & \pmstd{53.7}{11.7} & \pmstd{98.0}{1.0} & \pmstd{94.0}{3.0} & \best{\pmstd{56.3}{11.4}} \\
Random sideways motion & \pmstd{59.0}{7.0} & \pmstd{32.3}{4.0} & \pmstd{13.3}{1.5} & \best{\pmstd{70.0}{7.0}} & \best{\pmstd{46.7}{1.5}} & \best{\pmstd{14.3}{1.5}} \\
 
\bottomrule
\end{tabular}
\end{table}

Because maze backward rollouts span 32 blocks, prediction errors can compound over far longer paths than in LeWorldModel. \cref{tab:check} compares backward subgoals with and without the forward check on matched episodes across deterministic and stochastic mazes (re-evaluated jointly, explaining slight differences from \cref{tab:noise}). Omitting the check halves subgoal-generation calls, representing a small fraction of episode compute.

In both the deterministic maze and under Gaussian action noise, enabling or disabling the check yields comparable success at all distances. By contrast, under unobservable sideways drift, enabling the check lifts success from 59.0\% to 70.0\% at two rooms and from 32.3\% to 46.7\% at three rooms, likely because ambiguous backward transitions average distinct predecessors that fail forward verification.

In Cube, applying the forward check retains only 58\% of backward rollouts after five steps compared with 87\% in PushT and 91\% in Two-Room, even though normalized five-step backward prediction error is actually lower in Cube (0.18 versus 0.29 in PushT and 0.24 in Two-Room). Removing the check raises Cube success only marginally from $56.2 \pm 0.8$\% to $57.7 \pm 2.8$\% at 50 steps and from 65.5\% to $65.7 \pm 1.2$\% at 100 steps (compared with 54.8\% and 63.8\% for the stronger forward baseline), confirming that overly strict filtering does not account for the small gain in Cube.

In frozen H-JEPA (\cref{tab:hjepa}), enabling or disabling the check leaves Four-Room essentially unchanged while introducing a distance trade-off in AntMaze. At distance three, the check raises success from 54.5\% to 63.7\%, preventing backward subgoals from trailing the official baseline. At distance five, however, removing the check raises success further from 40.2\% to 47.7\%, likely because valid long-range subgoals near the start are otherwise filtered out. We keep the check in our primary results because all planner hyperparameters were fixed prior to evaluation, treating it overall as an optional safeguard against ambiguous backward steps.

\section{Effect of the backward loss on forward planning}
\label{app:forward}

\begin{table}[ht]
\centering
\caption{\textbf{Short-run forward planning and latent geometry.} Forward-planning success fraction and Spearman rank correlation between latent distance and shortest-path distance.}
\label{tab:forward}
\footnotesize
\setlength{\tabcolsep}{4pt}
\vlinetabs
\begin{adjustbox}{max width=\textwidth}
\begin{tabular}{@{\hspace{3pt}}l cc cc cc}
\toprule
& \multicolumn{2}{c}{Two-Room} & \multicolumn{2}{c}{Maze} & \multicolumn{2}{c}{Rank correlation} \\
\cmidrule(lr){2-3}\cmidrule(lr){4-5}\cmidrule(lr){6-7}
Training & 16 blocks & Other room & One room & Two rooms & Two-Room & Maze \\
\midrule
Forward ($\lambda = 0.09$) & \pmstd{0.65}{0.08} & \pmstd{0.62}{0.06} & \pmstd{0.95}{0.02} & \pmstd{0.69}{0.10} & \pmstd{0.47}{0.04} & \pmstd{0.27}{0.05} \\
Forward ($\lambda = 0.18$) & \pmstd{0.51}{0.04} & \pmstd{0.52}{0.05} & \pmstd{0.94}{0.03} & \pmstd{0.63}{0.08} & \pmstd{0.39}{0.07} & \pmstd{0.12}{0.07} \\
Forward with two-step prediction & \pmstd{0.85}{0.07} & \pmstd{0.85}{0.07} & \pmstd{0.92}{0.01} & \pmstd{0.56}{0.00} & \pmstd{0.66}{0.03} & \pmstd{0.51}{0.07} \\
Forward with action decoding & \pmstd{0.65}{0.10} & \pmstd{0.65}{0.12} & \pmstd{0.96}{0.02} & \pmstd{0.71}{0.07} & \pmstd{0.53}{0.03} & \pmstd{0.38}{0.02} \\
Both directions ($\lambda = 0.09$) & \pmstd{0.96}{0.03} & \pmstd{0.93}{0.01} & \pmstd{0.96}{0.01} & \pmstd{0.73}{0.06} & \pmstd{0.68}{0.01} & \pmstd{0.64}{0.05} \\
\rowcolor{black!10}Both directions ($\lambda = 0.18$) & \pmstd{0.99}{0.00} & \pmstd{0.96}{0.00} & \pmstd{0.97}{0.00} & \pmstd{0.81}{0.02} & \pmstd{0.60}{0.02} & \pmstd{0.51}{0.02} \\
\midrule
\multicolumn{7}{@{\hspace{3pt}}l}{\textit{Trained for three times as many steps}} \\
Forward ($\lambda = 0.09$) & \pmstd{0.82}{0.11} & \pmstd{0.81}{0.12} & \pmstd{0.96}{0.01} & \pmstd{0.82}{0.03} & \pmstd{0.46}{0.02} & \pmstd{0.24}{0.02} \\
Both directions ($\lambda = 0.09$) & \pmstd{0.87}{0.10} & \pmstd{0.93}{0.02} & \pmstd{0.98}{0.01} & \pmstd{0.83}{0.03} & \pmstd{0.58}{0.02} & \pmstd{0.52}{0.03} \\
 
\bottomrule
\end{tabular}
\end{adjustbox}
\end{table}

Beyond enabling backward subgoals, adding $\Lb$ modifies the geometry of the learned latent space. We isolate this representational effect in short 6000-step training runs on Two-Room and the nine-room maze using a forward planner that minimizes minimum distance along its trajectory (\cref{tab:forward}). Bidirectional training improves forward planning in Two-Room and, with $\lambda = 0.18$, for two-room maze goals, whereas doubling $\lambda$ alone hurts forward-only models. Predicting two steps forward achieves part of this gain in Two-Room yet none in the maze, while inverse action decoding offers minimal improvement.

We also compute the Spearman rank correlation between latent distance to the goal and true shortest-path distance across random rollouts from the same starting state. Bidirectional training increases this correlation substantially in both environments, indicating that latent distances align more closely with room connectivity.

Under three times longer training, however, the forward-only baseline reaches comparable accuracy in the maze and narrows the gap in Two-Room even while the rank-correlation gap persists. We therefore treat the representation effect as secondary while identifying backward subgoals at planning time as the principal mechanism behind \name{}.

\end{document}